\documentclass[journal]{ieeetran}

\usepackage{graphics}           
\usepackage{times}              
\usepackage{amsmath}            
\usepackage{amssymb}            
\usepackage{graphicx}
\usepackage{algorithm}
\usepackage[noend]{algpseudocode}
\usepackage{booktabs}
\usepackage{color}
\usepackage{subfigure}
\usepackage{multirow}
\usepackage{setspace}
\definecolor{instructioncolor}{rgb}{.5,.5,.5}
\usepackage{threeparttable}
\usepackage{xfrac}
\usepackage{makecell}
\usepackage{bbding}
\usepackage{balance}
\makeatletter
\usepackage[colorlinks=true,
            linkcolor=blue, 
            anchorcolor=blue, 
            citecolor=green
            ]{hyperref}

\renewcommand{\maketag@@@}[1]{\hbox{\m@th\normalsize\normalfont#1}}%
\makeatother

\usepackage[font=small]{caption}

\def\secref#1{Sec.~\ref{#1}}
\def\figref#1{Fig.~\ref{#1}}
\def\tabref#1{Tab.~\ref{#1}}
\def\eqref#1{Eq.~(\ref{#1})}

\makeatletter
\usepackage{xspace}
\DeclareRobustCommand\onedot{\futurelet\@let@token\@onedot}
\def\@onedot{\ifx\@let@token.\else.\null\fi\xspace}

\def\etal{{et al}\onedot}
\makeatother

\usepackage{array}
\newcolumntype{L}[1]{>{\raggedright\let\newline\\\arraybackslash\hspace{0pt}}m{#1}}
\newcolumntype{C}[1]{>{\centering\let\newline\\\arraybackslash\hspace{0pt}}m{#1}}
\newcolumntype{R}[1]{>{\raggedleft\let\newline\\\arraybackslash\hspace{0pt}}m{#1}}

\usepackage{url}
\usepackage[numbers,sort&compress]{natbib}

\title{HeLi-Loc: Heterogeneous LiDAR Global Localization for Autonomous Driving Systems}

\author{
        Ziyue Wang, 
        \quad 
        Chenghao Shi, 
        \quad 
        Junpeng Xu, 
        \quad 
        Ke Gui, 
        \quad 
        Shuaifeng Jiao, 
        \quad 
        Xieyuanli Chen,
        \quad 
        Huimin Lu
\thanks{This work has partially been funded by the Youth Independent Innovation Science Fund Project of the National University of Defense Technology (Grant ZK25-50), by the National Science Foundation of China (Grant No.62403478), by Young Elite Scientists Sponsorship Program by CAST (No.2023QNRC001), by Innovation Research Foundation of National University of Defense Technology (No. 25-ZZCX-ZXGC-01-04).(Corresponding author: Chenghao Shi.)}%
\thanks{All authors are with the College of Intelligence Science and Technology, and the National Key Laboratory of Equipment State Sensing and Smart Support, National University of Defense Technology, China. (e-mail: shichenghao17@nudt.edu.cn)}%
}

\begin{document}
\maketitle

\begin{abstract}

LiDAR-based localization is a fundamental capability for autonomous driving systems. End-to-end LiDAR localization methods have emerged as a promising paradigm, as they directly regress vehicle poses from raw LiDAR scans without relying on pre-built maps or extensive storage. Among these, Scene Coordinate Regression approaches have recently achieved notable success by regressing per-point world coordinates instead of predicting global poses directly, thereby effectively narrowing the domain gap and improving localization accuracy. However, despite their progress, existing SCR methods generalize poorly to heterogeneous LiDAR sensors, as they must simultaneously memorize scene structures and extract sensor-agnostic features.

To address this, we propose HeLi-Loc, which, to the best of our knowledge, is the first end-to-end localization framework specifically designed for heterogeneous LiDAR generalization in autonomous driving scenarios. Our framework integrates a pre-trained heterogeneous LiDAR place recognition module into an end-to-end pipeline to perform preliminary segment-level scene classification, which, in conjunction with a heterogeneously trained local feature backbone, yields substantial improvements in cross-sensor localization performance. We further design a continuous supervision strategy for segment classification that enhances the network's robustness against classification ambiguities near segment boundaries. In addition, we introduce a dense enhancement architecture featuring a sparse-to-dense regression mechanism, which supplies rich and reliable scene point candidates for final vehicle pose estimation. Extensive experiments on a heterogeneous LiDAR dataset collected from autonomous driving platforms demonstrate that our method significantly outperforms existing approaches. Notably, our method also achieves state-of-the-art performance under homogeneous settings, confirming its broad applicability. Code will be publicly available upon publication.

\end{abstract}


\section{Introduction}
LiDAR-based localization is a cornerstone of autonomous driving system~\cite{han2024epurate,chen2024end} and intelligent navigation~\cite{zhao2025indoor,fan2024integrating}, owing to its capacity to capture precise environmental geometry.
For localization in known environments, mainstream approaches rely on explicit map representations, which retrieve candidate scans from pre-built databases and subsequently perform registration for pose estimation~\cite{goswami2024salsa,Shi2024Fast,luo2025bevplace++}. However, this paradigm incurs  computationally expensive registration and substantial memory overhead for storing both map points and retrieval descriptors. In contrast, end-to-end localization methods circumvent these issues by embedding environmental priors directly into network parameters through either Absolute Pose Regression (APR)~\cite{wang2023hypliloc,li2024diffloc} or Scene Coordinate Regression (SCR)~\cite{li2023sgloc,li2025cvpr} training paradigms, thereby eliminating the need for memory-intensive maps and descriptors while enabling fast inference.

\begin{figure}[t]
\centering
\includegraphics[width=\columnwidth]{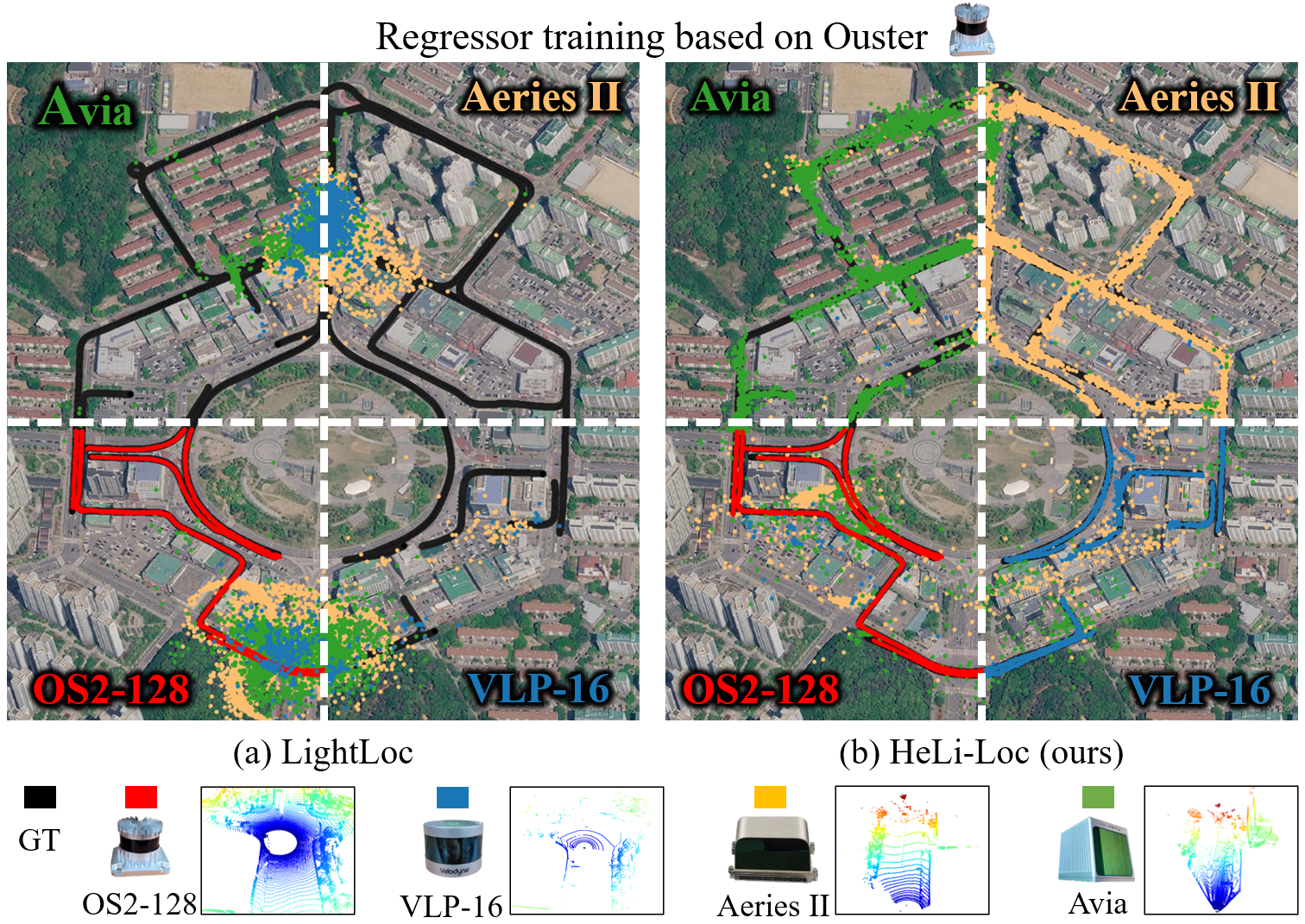}
\caption{
Existing end-to-end localization methods face significant challenges in cross-LiDAR generalization. In contrast, our method, trained solely on Ouster data for pose regression in new scenes, generalizes effectively to three heterogeneous LiDAR sensors with entirely different scanning modalities and field of view.
}
\vspace{-0.5cm}
\label{motivation}
\end{figure}

Despite the notable progress achieved by this paradigm in recent years, a critical challenge remains: the substantial domain gap between point clouds and poses predisposes networks to pattern matching, leading to poor generalization. Although the SCR training paradigm partially alleviates this domain gap, our empirical evaluations reveal that generalization issues persist severely, as show in \figref{motivation}. Moreover, this domain gap also poses significant obstacles to improving pose estimation accuracy. These problems are particularly pronounced in heterogeneous LiDAR settings, where a LiDAR B is required to localize based on the network trained exclusively with LiDAR A, without any additional fine-tuning. This setting demands that the network not only memorize scene structures but also extract transferable, localization-oriented features from LiDAR data, rather than relying on superficial pattern matching. To address these challenges, this paper investigates end-to-end localization across heterogeneous LiDARs and proposes HeLi-Loc, which, to the best of our knowledge, is the first end-to-end localization framework capable of operating on heterogeneous LiDAR sensors. 

Specifically, drawing inspiration from heterogeneous LiDAR place recognition techniques~\cite{jung2025helios}, we introduce an additional global feature encoder pretrained on multiple heterogeneous LiDAR sensors and retrain the local feature encoder using a mixture of heterogeneous LiDAR data.
The local feature encoder is designed to extract features that remain consistent across different LiDAR modalities, while the global feature encoder provides segment-level classification cues to narrow the retrieval scope, thereby improving localization accuracy. To further boost localization precision, inspired by Shi~\etal~\cite{Shi2024Fast}, we propose a novel dense-enhanced scene coordinate regression architecture. The core idea is to produce denser local features, providing more samples with strong local consistency and thereby improving the accuracy of pose estimation, which substantially mitigates the impact of regression errors from individual points, leading to improved overall localization accuracy. 



In summary, our main contributions are fourfold:
\begin{itemize}
\item We propose HeLi-Loc, a novel framework that achieves state-of-the-art end-to-end localization across heterogeneous LiDAR sensors. To the best of our knowledge, this is the first study to address heterogeneous LiDAR in end-to-end localization.

\item We integrate global feature backbone from heterogeneous LiDAR place recognition into our framework for segment classifying while preserving the end-to-end manner. This module relieves the pressure of direct global regression, and together with the heterogeneously trained local feature backbone, substantially boosts both robustness and accuracy in heterogeneous localization tasks.

\item We introduce a continuous supervision strategy for segment classification, which effectively improves robustness against classification errors and enhances overall localization performance.

\item We design a dense-enhanced regression module that enables coarse-to-fine pose estimation, further improving localization accuracy.

\end{itemize}

We conduct extensive experiments on diverse datasets, demonstrating that our method achieves superior performance in both heterogeneous and homogeneous settings, with each proposed component contributing meaningfully to the overall gains. Our code will be publicly released upon paper acceptance to facilitate future research.

\section{RELATED WORK}
\subsection{Absolute Pose Regression}
The absolute pose regression (APR) method aims to learn feature descriptions of the scene and then regress its pose. PointLoc~\cite{wang2021pointloc} is the first APR method based on LiDAR, which encodes features using PointNet++~\cite{qi2017pointnet++} followed by a self-attention module. Yu~\etal~\cite{yu2022lidar} proposes four different methods for feature extraction. Some studies~\cite{yu2023nidaloc,yu2022stcloc} have explored sequence constraints and achieved significant improvements. HypLiLoc~\cite{wang2023hypliloc} fuses multi-modal features in hyperbolic Euclidean space and achieves better results. FlashMix~\cite{goswami2025flashmix} uses a frozen, scene-uncertain backbone to extract local point descriptors, which are aggregated with an MLP mixer to predict the sensor's pose, greatly reducing the training time. DiffLoc~\cite{li2024diffloc} uses the basic model and a static object perception pool to learn robust features of range images and employs a diffusion model to extract features as a condition to learn pose restoration. BEVDiffLoc~\cite{wang2025iros} adopts the stable BEV feature extraction method and the merged sample data augmentation method, further improving localization performance.

The advantage of absolute pose regression lies in its simple network structure. However, methods that rely on global features often fail to encode detailed scene geometry information, which is essential for achieving accurate pose estimation. As a result, the localization accuracy of APR methods is generally limited. Although some diffusion-based approaches model pose regression as conditional pose generation and achieve comparatively higher accuracy, the substantially increased training time reduces the practical usability of such schemes.

\subsection{Scene Coordinate Regression}
Unlike the APR method, the scene coordinate regression (SCR) method maps points to their corresponding 3D coordinates in the scene, and then calculates the optimal transformation through RANSAC~\cite{fischler1981random} based geometric validation. SGLoc~\cite{li2023sgloc} employs sparse convolution to extract 3D features, and employs the Attention~\cite{yuan2023category} mechanism for multilayer feature fusion coding. LiSA~\cite{yang2024lisa} mitigates the impact of disruptive points in the scene by introducing semantic information. LightLoc~\cite{li2025cvpr} introduces sample classification guidance and redundant sample downsampling techniques, which greatly reduce training time while maintaining good localization accuracy. RALoc~\cite{yang2025raloc} introduces an equivariant network to canonicalize the input point clouds, mitigating rotation-related challenges during the pose estimation process. Mu~\etal~\cite{mu2026beyond} extends the positioning task scenario to drones, designing a coordinate independent feature initialization module and a locally invariant position encoding mechanism to cope with the large yaw rotation and altitude changes encountered during drone flight. GTR-Loc~\cite{yu2026gtr} introduces a novel text-assisted LiDAR localization framework that effectively generates and integrates geospatial text regularization to enhance localization accuracy.

Despite the promising progress of SCR-based LiDAR methods in end-to-end localization, their practical deployment remains limited to homogeneous LiDARs with identical scan patterns. For heterogeneous LiDARs with different scan patterns, significant gaps persist in generalizable feature extraction and coordinate regression, which ultimately leads to failure of the localization process. This limitation considerably undermines the practicality of such methods.

\subsection{Heterogeneous LiDAR Place Recognition}
Since no end-to-end heterogeneous LiDAR localization methods have been proposed to date, we draw inspiration from the related field of heterogeneous LiDAR place recognition. Jung~\etal~\cite{jung2024helipr} identified the limitations of existing LiDAR datasets and introduced HeLiPR, the first heterogeneous LiDAR dataset supporting inter-LiDAR place recognition with both nonrepetitive and spinning LiDARs.
In addition, Jung~\etal benchmarked several state-of-the-art place recognition methods on this dataset, revealing the limitations of conventional approaches across different LiDAR modalities and playing a crucial role in advancing research in this emerging field.
BTC~\cite{yuan2024btc} overcomes the point cloud sparsity problem inherent in Narrow-FOV LiDAR by constructing submaps that encode geometric feature points into stable triangular descriptors for position retrieval.
SOLiD~\cite{kim2024narrowing} builds a spatial organization based on distance elevation bins and azimuthal elevation bins to represent position, and achieves robust position descriptions through re-weighting based on vertical orientation information.
Although the above two methods show better performance in constructing features for narrow field LiDAR, they are difficult to effectively promote in heterogeneous global positioning scenarios where there are differences in resolution, field of view, and scanning methods.
MSOL~\cite{gao2025multi}, which relies on traditional geometric feature descriptors, achieves a reasonable success rate in this field. However, its use of sliding windows for multi-feature map retrieval is inefficient for real-time localization. In contrast, HeLiOS~\cite{jung2025helios} leverages deep learning but depends on the calculation of point cloud overlap in 3D space. Consequently, its generalization is largely confined to LiDAR types encountered during training, and its effectiveness on unseen sensors remains unverified.

\begin{figure*}[htbp]
\centering

\includegraphics[width=\textwidth]{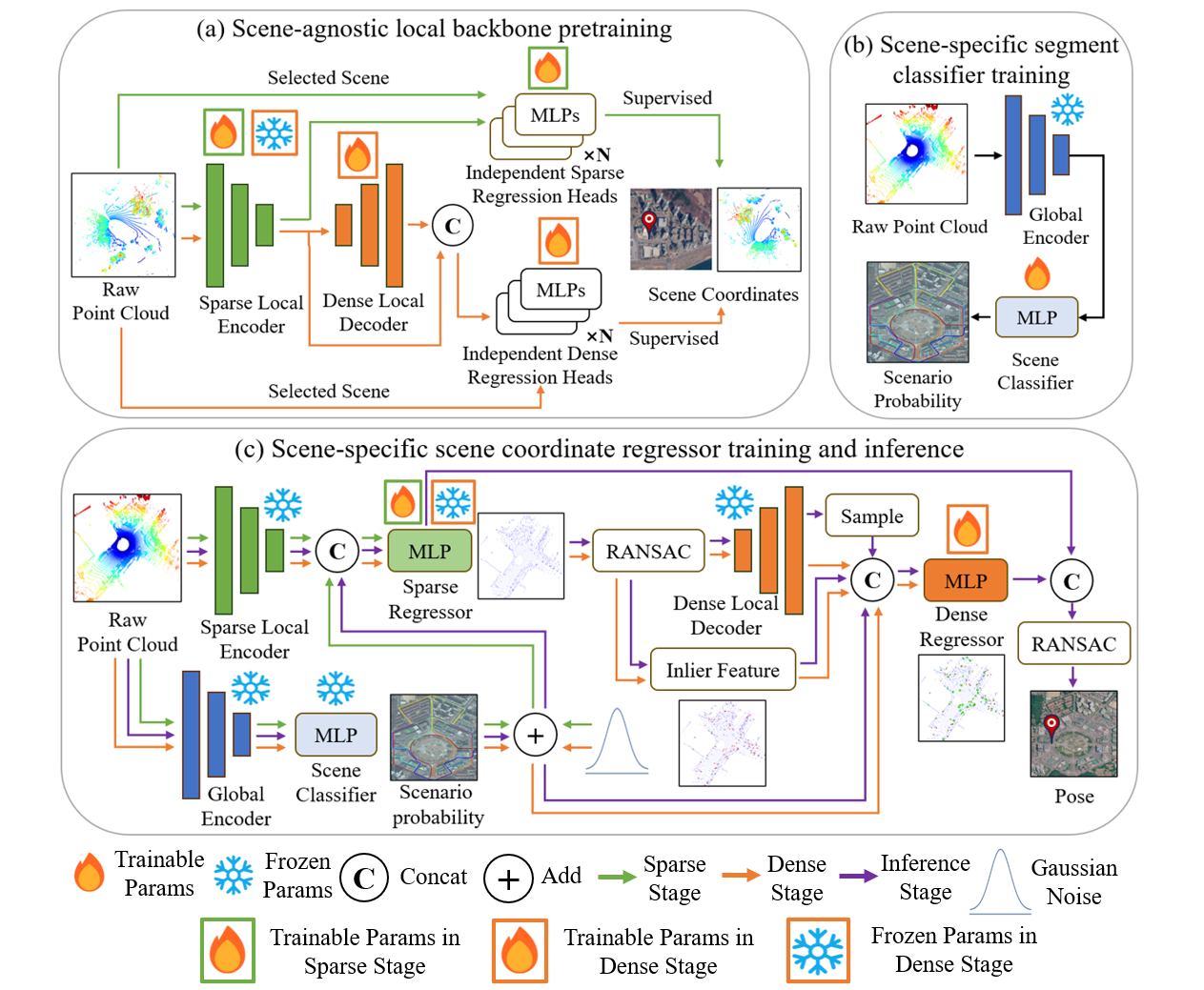}
\caption{
The training pipeline of HeLi-Loc consists of three stages. 
a) Scene-agnostic local backbone pretraining: we first jointly train the sparse local encoder with $N$ parallel sparse regressors across $N$ segments, then freeze the encoder and jointly train the dense local decoder with $N$ parallel dense regressors. These regressors are discarded after this stage.
b) Scene-specific segment classifier training: the segment classifier is trained with a pre-trained place recognition module to produce the segment probability distribution for the scan.
c) Scene-specific scene coordinate regressor training: we first train the sparse regressor using the segment probability features and sparse local features, followed by training the dense regressor using the segment probability features and dense local features.
We use the predicted sparse coordinates and randomly sampled dense coordinates to jointly estimate the pose.
}
\vspace{-0.2cm}
\label{pipline}
\end{figure*}

\section{METHODOLOGY}

The standard SCR formulation for end-to-end localization defines the task as learning a function $h_{\theta}$ that maps an input LiDAR point cloud $P = \{ p_i \}_{i=1}^{M}$ to per-point world coordinates $P_{\mathrm{w}} = h_{\theta}(f_\mathrm{s}(P))$, where each $p_i$ is defined in the sensor's local coordinate frame and $f_\mathrm{s}$  denotes a feature extraction module. These predicted world coordinates are subsequently used for pose estimation via a RANSAC-based algorithm.
However, this formulation faces an inherent trade-off between robustness and accuracy. To acquire robust feature representations, $f_\mathrm{s}$ typically employs a hierarchical downsampling architecture for multi-scale feature aggregation. While this strategy strengthens the representational capacity of the extracted features, it inevitably exacerbates the regression error at the point level due to the progressively reduced point density. Conversely, directly reducing the number of encoder layers or appending a decoder can increase the number of output points, but at the cost of compromising the representational fidelity of individual points, thereby undermining overall robustness. In contrast, we introduce an additional decoder $f_\mathrm{d}$ that reconstructs dense candidate points from the sparse yet informative features. This is followed by a coarse-to-fine pose estimation pipeline that jointly leverages both robust sparse points and dense points for pose estimation.

The overall architecture of our method is illustrated in~\figref{pipline}. The remainder of this section is organized as follows. In~\secref{sec:SDF}, we introduce the pretraining process of the backbone. In~\secref{sec:SC}, we describe the segment classifier, which extracts segment probability information to assist local feature regression. In~\secref{sec:SDR}, we present the two-stage scene coordinate regressor that regresses world coordinates from local features guided by segment probabilities. In~\secref{sec:CFE}, we detail the coarse-to-fine pose estimation method, which selects appropriate samples for pose calculation to achieve higher localization accuracy.

\subsection{Two-Stage Local Backbone Pretraining}
\label{sec:SDF}
As discussed above, typical end-to-end localization methods adopt an encoder-only architecture that maps point clouds to sparse yet robust features for world coordinate regression. In contrast, our method employs an encoder-decoder architecture that jointly leverages both sparse robust features and dense features for coordinate prediction. Specifically, we adopt the encoder backbone of LightLoc~\cite{li2025cvpr}, a lightweight sparse-convolution-based FCN~\cite{choy20194d}, and augment it with an additional decoder module for dense feature extraction.

End-to-end training of the entire network from scratch is challenging for scene coordinate regression tasks, and its difficulty is further amplified in heterogeneous LiDAR scenarios, where the network must simultaneously learn scene-agnostic representations while capturing modality-invariant features across different sensor types.
Inspired by ACE~\cite{brachmann2023accelerated}, we decompose this task into two parts: learning scene-agnostic feature extraction and learning scene-specific memory encoding. To enable the features to adapt to different LiDAR modalities, we pre-train our feature backbone on a diverse dataset spanning multiple scenes and multiple LiDAR sensors, employing end-to-end localization as the supervisory task. 

We adopt a two-stage training strategy. In the first stage, we train the model using only sparse features. In the second stage, we freeze the encoder and fine-tune exclusively the dense feature extraction module, which in practice accelerates convergence.
Specifically, during sparse local feature training, we partition each scene into $N$ spatial segments and assign an independent MLP-based regressor $h_\mathrm{s}$ to each segment. For an input point cloud, we quantize 3D point coordinates using a quantization step $q_\mathrm{l}$, yielding a set $P = \{ p_i \mid i = 1, \dots, M \}$ consisting of $M$ points, the points are first downsampled by the encoder $f_\mathrm{s}$ to obtain sparse features, and then fed into the corresponding regressor selected by the segment index $j$ to predict their world coordinates as $P_\mathrm{w} = h_\mathrm{s}^{j}(f_\mathrm{s}(P))$, where $P_\mathrm{w} = \{ p_{\mathrm{w}i} \mid i = 1, \dots, M_\mathrm{s} \}$ and $M_\mathrm{s} = M / 8$. This design encourages the backbone to adapt to various regressors, thereby learning more transferable features. The training objective is to minimize the discrepancy between the ground-truth points $p^*_i \in P^*$ and the predictions $p_{\mathrm{w}i} \in P_{\mathrm{w}}$. We employ the $L_1$ loss, defined as:
\begin{equation}
\label{eq1}
L_{\mathrm{pre}} = \frac{1}{M_\mathrm{s}} \sum_{i=1}^{M_\mathrm{s}} \| p_{\mathrm{w}i} - p_i^* \|_1.
\end{equation}

In the dense training stage, the encoder is frozen. Analogous to the sparse feature training, the dense regression head $h_\mathrm{d}^{j}$ is selected based on the segment index $j$ to predict the dense point cloud in world coordinates as $P^{\prime}_\mathrm{w} = \{ p^{\prime}_{\mathrm{w}i} \mid i = 1, \dots, M_\mathrm{d} \}$, where $M_\mathrm{d} = M / 2$. To enable the upsampling dense feature extractor to capture finer-grained local information, we adopt a feature concatenation strategy that combines sparse local features with their neighboring dense local features. A dense regressor is then employed to predict the world coordinates as follows:
\begin{equation}
\label{eq2}
P^{\prime}_{\mathrm{w}} = h_\mathrm{d}^{j} \big( \text{Concat}\big( \text{Match}(f_\mathrm{s}(P)),\ f_\mathrm{d}(f_\mathrm{s}(P)) \big) \big),
\end{equation}
where $\text{Concat}(\cdot)$ denotes feature concatenation, and $\text{Match}(\cdot)$ indicates the operation that selects, for each dense point, the local features of its corresponding central sparse point. The $L_1$ loss is likewise adopted for training in this stage.

\subsection{Segment Classification with Continuous Label Smoothing}
\label{sec:SC}

Point-level pose regression in large-scale outdoor scenes presents significant challenges. Recent work~\cite{li2025cvpr} addresses this by partitioning the scene into multiple segments and generating a global scene descriptor via max pooling of all local features, which is then used to identify the most relevant segment, thereby substantially improving the robustness of large-scale localization. In heterogeneous LiDAR localization tasks, the differing fields of view across LiDAR sensors make it difficult for max pooling to produce sufficiently robust global descriptors to cope with this challenge. Moreover, this discrepancy can cause conventional distance-based sampling to inadvertently introduce false positive samples during training. The recent heterogeneous LiDAR place recognition method HeLiOS~\cite{jung2025helios} tackles the problem of uneven local feature quantities in heterogeneous LiDAR by employing a clustering method~\cite{izquierdo2024optimal} that is less sensitive to such variations, and utilizes point-cloud-overlap-based positive sample mining to address the false positive problem, thereby providing more consistent constraints and improving place recognition accuracy.

Inspired by this, we adopt the pretrained HeLiOS~\cite{jung2025helios} as our global feature extraction module. Following~\cite{li2025cvpr}, we concatenate an MLP and train it to output the corresponding segment probability distribution to assist end-to-end localization. Specifically:
\begin{equation}
\label{eq3}
l = \text{SC}\big(G\left(\bar P\right)\big)
\end{equation}
where $\text{SC}(\cdot)$ denotes the segment classifier, $G$ denotes the pretrained module and $\bar P$ denotes the input point cloud quantized using a quantization step size of $q_\mathrm{g}$.

Typically, the training of the segment classifier follows a simple one-hot supervision signal~\cite{li2025cvpr}, i.e., they first apply the K-means algorithm to partition the training poses into $k$ clusters, thereby generating classification labels $l^* = \{ l_i^* \}_{i=1}^{k}$ for the corresponding point clouds based on which segment the current frame belongs to, formulated as:
\begin{equation}
l_i^* =
\begin{cases} 
1, & \text{if } i = \displaystyle \arg\min_{j \in \{1, 2, \ldots, k\}} \| T - C_j \|^2 \\[10pt]
0, & \text{otherwise},
\end{cases}
\end{equation}
where $T$ denotes the training pose and $C_j$ represents the position of the $j$-th cluster center.

However, this one-hot supervision encourages overfitting to a narrow classification task. For localization, the key is whether segment-level information can effectively reduce the pose search space. For point clouds near segment boundaries, a hard label is often inappropriate, and over-pursuing classification accuracy in such regions may harm robustness. We therefore propose a continuous supervision signal, formulated as:
\begin{equation}
\label{eq5}
l_i^* = \frac{\frac{1}{\|T - C_i\|_{2}}}{\sum_{j=1}^{k} \frac{1}{\|T - C_j\|_{2}}}
\end{equation}

Compared with labels directly generated by clustering, this classification label generation method produces smoother supervisory signals at segment boundaries, which is beneficial for the stable training of segment classifiers.

The loss is then calculated as:
\begin{equation}
\label{eq6}
L_{\mathrm{cls}} = -\sum_{i=1}^{k} \left( l_i^* (1 - \epsilon) + \frac{\epsilon}{k} \right) \log(l_i),
\end{equation}
where $l_i$ denotes the predicted probability and $\epsilon$ is a smoothing factor set to 0.1.
Finally, we normalize the probability distribution feature of the samples to guide regression learning.

While local and global features are designed to learn scene-agnostic and generalizable representations across diverse environments, the segment classifier is introduced to perform preliminary scene-specific encoding and categorization. This design alleviates the burden on the subsequent regressors, allowing them to focus more effectively on precise pose regression.

\subsection{Two-Stage Scene Coordinate Regressor}
\label{sec:SDR}
With the local features and the preliminary segment classification probabilities obtained, we now proceed to scene coordinate regression.

Our regressor comprises two components: a sparse regressor and a dense regressor, which handle pose regression from sparse and dense features, respectively. Both regressors are implemented as simple yet effective MLP networks. For the sparse regressor, following GLACE~\cite{wang2024glace}, we augment the input by concatenating the local features with global classification features corrupted with additive Gaussian noise $\Delta l \sim \mathcal{N}(\mathbf{0}, \sigma^2)$ with a standard deviation of $\sigma = 0.1$, formulated as:
\begin{equation}
\label{eq7}
\bar F_\mathrm{s} = \text{Concat}\big( (l + \Delta l),\ f_\mathrm{s}(P) \big),
\end{equation}
The sparse regressor $h_\mathrm{s}$ then outputs the sparse candidate map points $P_\mathrm{w} = h_\mathrm{s}(\bar F_\mathrm{s})$. 
Similarly, for the dense regressor, we concatenate the features from the dense local decoder, the corresponding sparse features, and the noise-augmented global classification features to produce dense candidate map points. 

For dense regressor training, we adopt a two-stage strategy similar to that described in~\secref{sec:SDF} for the pre-training stage. We first train only the sparse regressor, then freeze its parameters and proceed to train the dense regressor. Notably, in the end-to-end localization training stage, both the sparse and dense regressors are required to memorize the entire scene using a single regressor each. Furthermore, during dense regressor training, we first apply RANSAC to the sparse regression outputs to select inlier points together with their associated features, which are subsequently fed into the dense regressor formulated as:
\begin{equation}
\label{eq8}
\begin{aligned}
\bar F_\mathrm{d} = \text{Concat}\big( &(l + \Delta l),\ \text{Match}(\text{Inlier}(f_\mathrm{s}(P))),\\ &f_\mathrm{d}(\text{Inlier}(f_\mathrm{s}(P))) \big),
\end{aligned}
\end{equation}
where $\text{Inlier}(\cdot)$ denotes inliers filtered by RANSAC.
The dense regressor $h_\mathrm{d}$ then outputs the sparse candidate map points $P^{\prime}_\mathrm{w} = h_\mathrm{d}(\bar F_\mathrm{d})$. 
This pre-filtering step effectively removes low-quality correspondences and prevents data contamination. Empirically, this strategy facilitates faster convergence.


\begin{figure*}[htbp]
\centering
\includegraphics[width=\textwidth]{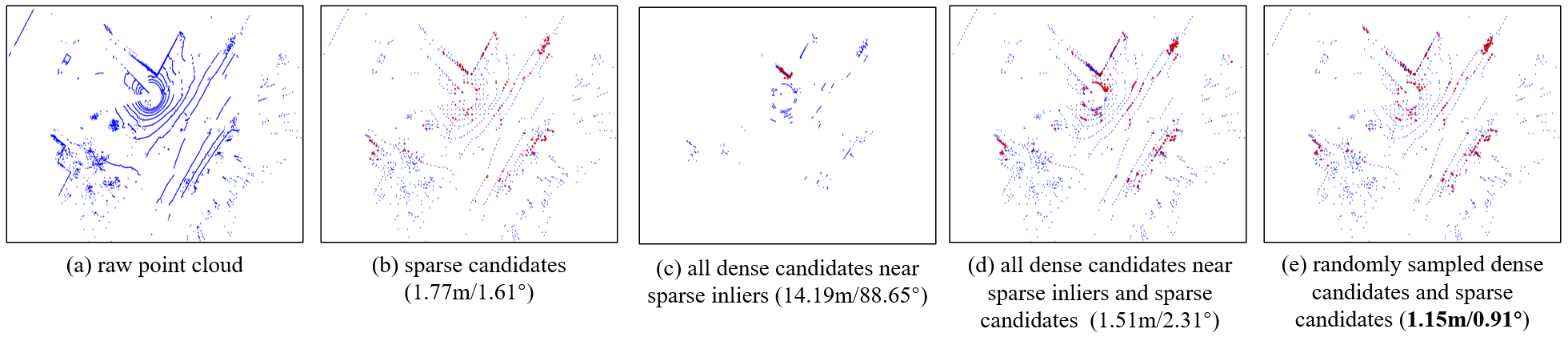}
\caption{Visualization of candidate point selection strategies. The selected candidates (\textcolor{blue}{blue}) and the inliers (\textcolor{red}{red}) identified by RANSAC are visualized. The translation and rotation errors of the final estimated pose are also presented.}
\vspace{-0.2cm}
\label{Dense selection}
\end{figure*}

\subsection{Coarse to Fine Pose Estimation}
\label{sec:CFE}

Inspired by~\cite{Shi2024Fast}, we adopt a coarse-to-fine pose estimation pipeline during inference. However, unlike the feature-matching setting in~\cite{Shi2024Fast}, our task does not involve a given target point cloud for registration. Therefore, we only draw inspiration from the idea and re-design the specific pipeline to suit our task.



The underlying principle is that sparse points possess stronger representational capacity and discriminability, making them suitable for initial pose estimation. The coarse pose is then used to filter reliable inliers, which are subsequently refined using dense points regressed from these inliers for final pose estimation.

In point cloud registration tasks, sparse points are typically obtained through coarse voxel downsampling. Consequently, when matching two different point cloud frames, there inherently exist larger correspondence errors due to the sparsity and non-uniform distribution of the points. Therefore, in registration tasks, it is common practice to exclude sparse points from the final pose estimation after obtaining reliable correspondences, relying instead solely on dense points. However, in end-to-end scene coordinate regression tasks, the primary source of error originates from pose regression inaccuracies, which are inherently constrained by the representational power of the learned features. To this end, in our inference pipeline, we retain both sparse and dense points for RANSAC-based pose solving. For dense points, we observe that the non-uniform distribution of point clouds poses additional challenges. As shown in ~\figref{Dense selection}, overly clustered dense points exhibit high local consistency, which amplifies the impact of local prediction errors on pose estimation. Moreover, such clustering results in overly short measurement baselines, further degrading overall localization performance.

Specifically, to address this issue, we apply the dense feature backbone to the selected sparse regions and randomly sample $s$ dense points within each region to obtain approximately uniformly distributed dense samples.
Then, by combining the sparse samples with the randomly sampled dense samples, a second RANSAC is performed to estimate the final pose.

\section{EXPERIMENTAL EVALUATION}

The experiments are conducted to demonstrate that: (i) our method achieves state-of-the-art end-to-end localization performance on heterogeneous LiDAR sensors; (ii) our approach exhibits superior accuracy and robustness in homogeneous LiDAR localization settings; and (iii) each of the proposed modules plays a critical role in the overall localization performance improvement.

The following configuration is consistently applied across all experiments. Point clouds are cropped to a radius of $100$ meters. In the local feature extraction branch, 3D coordinates are quantized with a step size of $q_\mathrm{l} = 0.25$ to preserve fine-grained details. Conversely, for the global branch, we adopt a quantization step of $q_\mathrm{g} = 1.0$ to maintain compatibility with the pre-trained model's input specifications. For segment classification, the number of clusters is set to $k = 25$. To accelerate training, we maintain a GPU buffer for global feature storage and perform $50$ epochs of classification training.
During the SCR training stage, the sparse regressor is trained for $30$ epochs with a batch size of $32$, while the dense regressor is trained for $30$ epochs with a batch size of $16$. Optimization is performed using the AdamW optimizer~\cite{loshchilov2017decoupled} with a learning rate cyclically varying between $5\times10^{-4}$ and $5\times10^{-3}$, following a one-cycle schedule~\cite{smith2019super}. During inference, for the narrow Town scene, we randomly sample $s = 1$ dense point near each sparse inlier, and $s = 3$ dense points for all other scenes, to perform RANSAC-based pose refinement. All experiments are conducted on a single NVIDIA RTX 4090 GPU.

\begin{table*}[t]

		\setlength\tabcolsep{6pt}
\centering
\caption{Heterogeneous localization performance on the Roundabout and Town scenes in the HeLiPR dataset. We report the success rate (\%), along with the median translation error (m) and orientation error (°). The best results are highlighted in bold, the second best results are underlined.}
\begin{tabular}{lcccccccc}

\hline
\multicolumn{9}{c}{\emph{Roundabout}} \\ \hline
 & \multicolumn{2}{c}{Homo Baseline} & \multicolumn{6}{c}{Hetero Test} \\ \cmidrule(r){2-3}\cmidrule(r){4-9}
 & \multicolumn{2}{c}{O-O}           & \multicolumn{2}{c}{O-V} & \multicolumn{2}{c}{O-A} & \multicolumn{2}{c}{O-L} \\ \cmidrule(r){2-3}\cmidrule(r){4-5}\cmidrule(r){6-7}\cmidrule(r){8-9}
 & SR           & MedTE/MedRE           & SR      & MedTE/MedRE       & SR       & MedTE/MedRE      & SR        & MedTE/MedRE       \\ \hline
FlashMix~\cite{goswami2025flashmix}      &86.2 &  2.33/1.85 & 0.1                    &     304.05/62.22       &    0.3         &        300.39/109.56                   &           0.1             &             302.61/109.18 \\
SGLoc~\cite{li2023sgloc}      & 30.6 & 6.26/1.74 & 0.8 & 33.17/38.31 & 1.9 & 23.57/20.52 & 2.8 & 26.76/20.72           \\
LightLoc~\cite{li2025cvpr}     &99.3 &   0.72/\underline{0.60}     &      4.4  &   208.22/66.82   &     7.3      &       343.56/85.51    &   2.5   &      433.62/86.89                     \\ \hline
LightLoc-L   &99.1 & 0.82/0.70  &      45.1         &     5.61/7.66     &      45.5    &       6.01/5.87       &     15.2        &        315.51/70.16               \\
LightLoc-G   &99.5 & \textbf{0.67}/\textbf{0.57} &     26.1     &     9.14/12.25      &    46.3   &                   5.46/5.54        &     31.0      &    11.31/10.57       \\
LightLoc-LG   &99.1 &0.82/0.72  & 81.8 & 1.70/2.51 &  65.7 & 2.89/2.99 & \textbf{52.7}   & \underline{4.47}/\underline{4.81}    \\
HeLi-Loc-C &\textbf{99.6} &  \textbf{0.67}/0.61 & \underline{88.2}   &     \underline{1.35}/\underline{1.92} & \underline{80.4} &  \underline{2.03}/\underline{1.98} &  51.5  & 4.55/4.92         \\
HeLi-Loc        &\textbf{99.6} & \textbf{0.67}/0.61      &    \textbf{88.7}    &     \textbf{1.31}/\textbf{1.89}     &      \textbf{81.0}    &   \textbf{1.92}/\textbf{1.92}  &      \underline{52.5}        &    \textbf{4.24}/\textbf{4.79}        \\ \hline
\multicolumn{9}{c}{\emph{Town}} \\ \hline
 & \multicolumn{2}{c}{Homo Baseline} & \multicolumn{6}{c}{Hetero Test} \\ \cmidrule(r){2-3}\cmidrule(r){4-9}
 & \multicolumn{2}{c}{O-O}           & \multicolumn{2}{c}{O-V} & \multicolumn{2}{c}{O-A} & \multicolumn{2}{c}{O-L} \\ \cmidrule(r){2-3}\cmidrule(r){4-5}\cmidrule(r){6-7}\cmidrule(r){8-9}
 & SR           & MedTE/MedRE           & SR      & MedTE/MedRE       & SR       & MedTE/MedRE      & SR        & MedTE/MedRE       \\ \hline
 FlashMix~\cite{goswami2025flashmix}      & 73.7 &  2.41/2.01     &  0.5                      &          275.95/94.15                 &        0.9           &  238.04/69.24                         &        0.7                &   206.80/69.53                        \\
SGLoc~\cite{li2023sgloc}      & 22.2 & 7.64/2.60 & 0.6           & 39.79/50.66   & 1.6 & 28.13/24.20 & 2.2 & 27.96/20.48                          \\
LightLoc~\cite{li2025cvpr}      &99.2 & 0.62/\textbf{0.66}      &      1.3     &     261.32/69.04     &       11.6     &       229.29/75.67      &       4.5      &     252.71/73.11          \\ \hline
LightLoc-L    &98.3 & 0.83/0.96 &        43.6                &           6.46/8.29                &               51.7         &         4.08/4.86                  &         23.1               &           179.18/43.44                \\
LightLoc-G    &99.5 &0.64/0.67 &       16.6      &     12.18/21.42       &   59.8       &     3.48/4.28      &           51.3       &              4.39/5.61             \\
LightLoc-LG    & 99.0 & 0.76/0.88 & 69.5 &  2.07/3.39 & 74.6 & 1.96/2.43 & 67.8 & 2.61/3.46   \\
HeLi-Loc-C  &\textbf{99.6} & \textbf{0.60}/\underline{0.74}   &       \underline{79.3}  &     \underline{1.45}/\textbf{2.39}     &     \underline{80.9}       &    \underline{1.59}/\underline{2.00}    &       \underline{73.7}    &     \underline{1.96}/\underline{2.74}      \\
HeLi-Loc         &\textbf{99.6} & \textbf{0.60}/\underline{0.74}    &     \textbf{79.6}   &      \textbf{1.37}/\underline{2.40}         &   \textbf{81.5}   &         \textbf{1.54}/\textbf{1.98}        &       \textbf{74.3}     &     \textbf{1.87}/\textbf{2.70}         \\ \hline      
\end{tabular}
\label{hetero}
\end{table*}

\begin{figure*}[htbp]
\centering
\includegraphics[width=\textwidth]{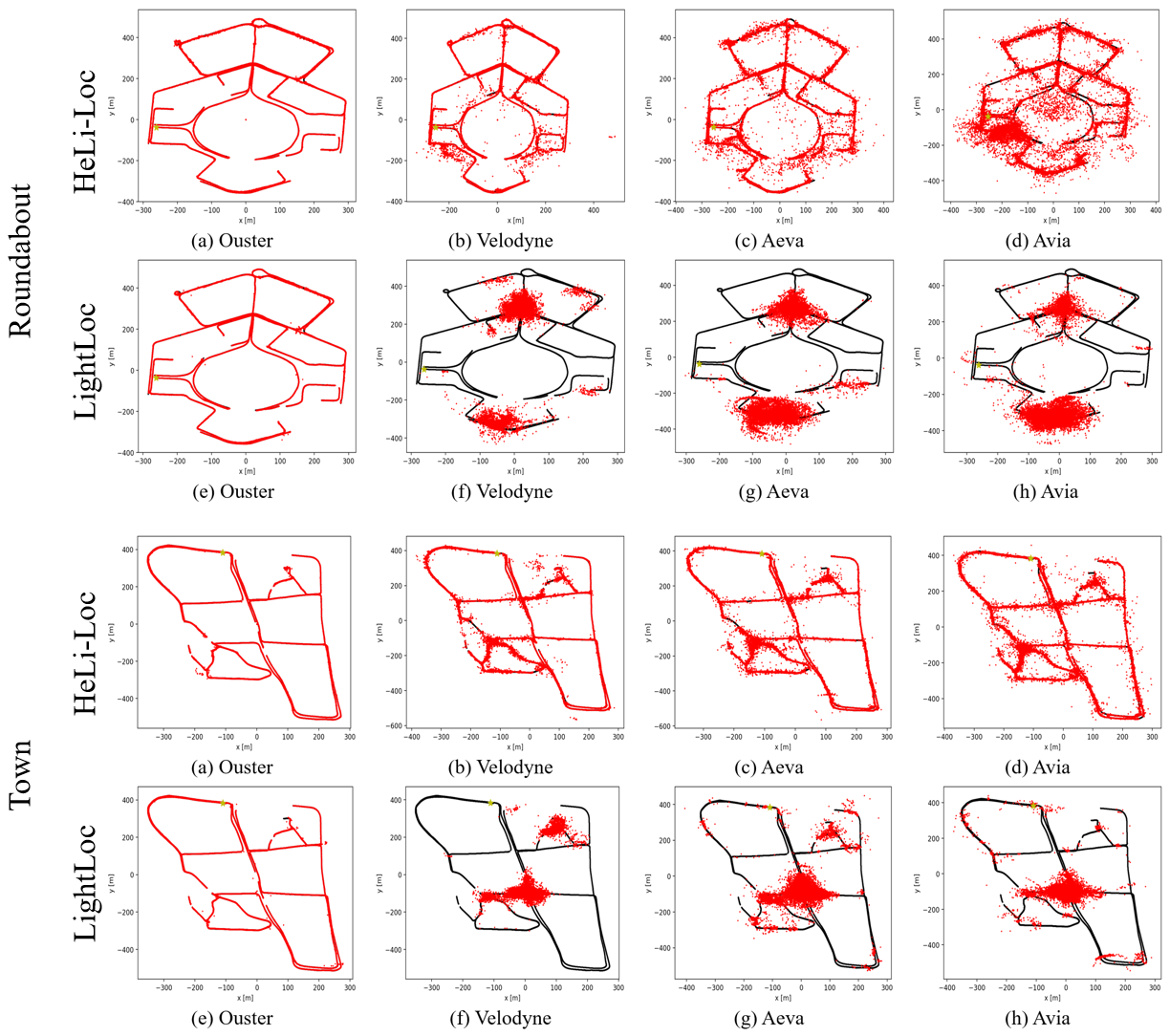}
\caption{The trajectory of the proposed method (top) and the baseline method LightLoc (bottom) on the Roundabout scene and Town scene. The ground truth and predictions are shown in black and red, respectively. The star marks the starting position.}
\vspace{-0.2cm}
\label{heter_result}
\end{figure*}

\subsection{Heterogeneous LiDAR Localization}
\textbf{Datasets.}  We use the HeLiPR dataset~\cite{jung2024helipr} for training and evaluation. HeLiPR is the first heterogeneous LiDAR dataset supporting inter-LiDAR place recognition with both non-repetitive and spinning LiDARs. It contains four different types of LiDAR sensors: OS2-128 (hereafter referred to as O), Livox Avia (L), Aeva Aeries II (A), and VLP-16C (V), each with distinct resolution and scanning patterns. The dataset covers diverse environments, ranging from urban cityscapes to high-dynamic freeways, over a month-long collection period, which sufficiently assesses the adaptability and robustness of our algorithm across various scenarios. 

For local encoder pre-training, we utilize the DCC 04, KAIST 04, and Riverside 04 sequences, combining data from four distinct LiDAR sensors to form a total of 106k training samples. The global encoder is initialized with the pre-trained open-source HeLiOS~\cite{jung2025helios}, which is trained on DCC 04-06, KAIST 04-06, and Riverside 04-06 sequences. 
We perform end-to-end localization experiments on the Roundabout and Town scenarios, where sequences 01 and 02 serve as the training set (using only Ouster data for training) and sequence 03 serves as the test set (including all LiDAR types).

Since end-to-end localization methods are not designed to generalize to unseen regions and struggle with reverse-direction scans, we follow the prior work~\cite{li2023sgloc,li2025cvpr,yang2024lisa,li2024diffloc,goswami2025flashmix} and exclude such scenarios from our experiments.


\textbf{Baselines and Evaluation Metrics.}
Since no method has been specifically designed for heterogeneous LiDAR localization to date, we select the state-of-the-art regression-based LiDAR localization methods as our baselines: FlashMix~\cite{goswami2025flashmix}, SGLoc~\cite{li2023sgloc}, and LightLoc~\cite{li2025cvpr}. All baselines are trained under identical settings to ensure a fair comparison. For more comprehensive evaluation, we additionally incorporate our proposed modules—specifically designed for heterogeneous settings—into the baseline framework, yielding four variants that demonstrate the advantages of our approach: (1) LightLoc-L, which mixes multiple LiDAR data for hybrid training of the local feature backbone; (2) LightLoc-G, which replaces global max pooling with a pre-trained place recognition module; (3) LightLoc-LG, which combines the improved modules from (1) and (2); and (4) HeLi-Loc-C, which computes the coarse pose using only sparse points.
To avoid the uncontrollable impact of localization failures, following~\cite{wang2024glace}, all methods are evaluated using median translation error (MedTE) and median rotation errors (MedRE). In addition, we report the localization success rate (SR) under a threshold of 5\,m and 10°.

\textbf{Results.}
We report results on both the Ouster (O-O) setting and three other LiDAR types: VLP-16 (O-V), Aeva (O-A), and Livox Avia (O-L), as in~\tabref{hetero}. Notably, the test scenes are unseen during the backbone pre-training, and only Ouster data is used for training the classifier and regressors. The results indicate that while existing approaches perform effectively under homogeneous LiDAR conditions, they exhibit poor generalization capability on heterogeneous LiDARs. We visualize the localization results in~\figref{heter_result}.

To better demonstrate the effectiveness of our method, we integrate several key designs from our network into the current state-of-the-art baseline, resulting in three variants: (i) {LightLoc-L}, which refers to LightLoc equipped with our mixed multi-LiDAR pretrained local feature backbone; (ii) {LightLoc-G}, which replaces global max pooling with our pretrained place recognition module; (iii) {LightLoc-LG}, which combines the improved modules from (i) and (ii) ; and (iv) {HeLi-Loc-C}, which refers to our Heli-Loc ablating our dense enhancement module. Comparing {LightLoc-L} with the baseline, we observe that hybrid training on multi-LiDAR data significantly improves localization performance on the other LiDAR types, demonstrating the effectiveness of our local feature pretraining strategy. Comparing {LightLoc-G} with the baseline, we observe that the pretrained place recognition module is more effective than the global max pooling operation in extracting global features with strong generalization capability and in assisting local feature regression, demonstrating the effectiveness of our global feature extraction strategy. Comparing {LightLoc-LG} with {LightLoc-L} and {LightLoc-G}, we observe that improving generalization from both global and local perspectives has a significant impact on overall localization performance, validating the effectiveness of our overall localization architecture. Comparing {HeLi-Loc-C} with {LightLoc-LG}, we observed that classification features trained under continuous supervision can improve the localization success rate. Finally, comparing {HeLi-Loc} with {HeLi-Loc-C}, we observe that our proposed dense point enhancement scheme consistently improves localization performance, further validating its effectiveness.

\subsection{Homogeneous LiDAR Localization}
While this work is primarily motivated by the challenges of heterogeneous LiDAR localization, most of our proposed modules are not limited to this setting. In this section, we demonstrate their effectiveness in the homogeneous setting. 
However, we find that the pre-trained global encoder, unlike other modules, does not improve performance in this setting. We attribute this to the large quantization step size, which blurs geometric details and hinders fine-grained localization. We therefore replace it with max pooling, following~\cite{li2025cvpr}, for all homogeneous experiments, while keeping the local feature encoder pre-trained on nuScenes, also per~\cite{li2025cvpr}.

\textbf{Datasets.}  For homogeneous localization, we benchmark our method on the NCLT~\cite{carlevaris2016university} and QEOxford~\cite{li2023sgloc} datasets, following~\cite{li2025cvpr}. The NCLT dataset provides a variety of scenarios, including both outdoor and indoor environments with varying structural complexities. Each trajectory is approximately 5.5\,km in length, captured by a Velodyne HDL-32E LiDAR. The QEOxford dataset is a refined version of the Oxford Radar RobotCar dataset~\cite{barnes2020oxford} (Oxford) by correcting the GPS/INS measurement error. This dataset is collected in urban scenes, with each trajectory spanning approximately 10\,km and encompassing diverse weather and traffic conditions.

We adopt the following data splits. For the NCLT dataset, the sequences acquired on 2012-01-22, 2012-02-02, 2012-02-18, and 2012-05-11 are used for training, while those from 2012-02-12, 2012-02-19, 2012-03-31, and 2012-05-26 are reserved for testing. For the QEOxford dataset, we adopt the sequences 11-14-02-26, 14-12-05-52, 14-14-48-55, and 18-15-20-12 as the training set, and sequences 15-13-06-37, 17-13-26-39, 17-14-03-00, and 18-14-14-42 as the test set.

\textbf{Baselines and Evaluation Metrics.}
 We compare against several state-of-the-art regression-based LiDAR localization methods, including four APR approaches: NIDALoc~\cite{yu2023nidaloc}, FlashMix~\cite{goswami2025flashmix}, HypLiLoc~\cite{wang2023hypliloc}, and DiffLoc~\cite{li2024diffloc}, and four SCR methods: SGLoc~\cite{li2023sgloc}, LiSA~\cite{yang2024lisa}, GTR-Loc~\cite{yu2026gtr}, and LightLoc~\cite{li2025cvpr}. In addition, HeLi-Loc-C is also included for comparison. Following the evaluation protocol of LightLoc~\cite{li2025cvpr}, we report the mean translation error (MTE) and mean rotation error (MRE) averaged over all test trajectories to assess localization accuracy.

\begin{table*}[t]
		\setlength\tabcolsep{6pt}
\centering
\caption{Homogeneous localization performance on the NCLT and QEOxford dataset. We report the mean position error (m) and orientation error (°). The best results are highlighted in bold, the second best results are underlined.}
\begin{tabular}{clccccc}
\hline
\multicolumn{7}{c}{\emph{NCLT}} \\ \hline
\multicolumn{1}{l}{} &  & \multicolumn{1}{c}{2012-02-12} & \multicolumn{1}{c}{2012-02-19} & \multicolumn{1}{c}{2012-03-31} & \multicolumn{1}{c}{2012-05-26} & \multicolumn{1}{c}{Avg.} \\ \hline
& &\multicolumn{1}{c}{MTE/MRE} &\multicolumn{1}{c}{MTE/MRE} &\multicolumn{1}{c}{MTE/MRE} &\multicolumn{1}{c}{MTE/MRE} & \multicolumn{1}{c}{MTE/MRE} \\ \hline
\multirow{4}{*}{\rotatebox[origin=c]{90}{APR}} &NIDALoc~\cite{yu2023nidaloc} & 4.48/3.59  & 3.14/\underline{2.52} & 3.67/3.46 & 6.32/4.67 & 4.40/3.56  \\
&FlashMix~\cite{goswami2025flashmix}  & 2.59/4.27 & \underline{1.54}/3.26 & \underline{1.42}/3.65 & 4.96/5.80 & 2.63/4.25  \\
&HypLiLoc~\cite{wang2023hypliloc} & \underline{1.71}/\underline{3.56} & 1.68/2.69 & 1.52/\underline{2.90} & \underline{2.29}/\underline{3.34} & \underline{1.80}/\underline{3.12}  \\
&DiffLoc~\cite{li2024diffloc} & \textbf{0.99/2.40} & \textbf{0.92/2.14} & \textbf{0.98/2.27} & \textbf{1.36/2.48} &   \textbf{1.06/2.32} \\ \hline
\multirow{6}{*}{\rotatebox[origin=c]{90}{SCR}} &SGLoc~\cite{li2023sgloc} & 1.20/3.08 & 1.20/3.05 & 1.12/3.28 & 3.48/4.43 & 1.75/3.46 \\
&LiSA~\cite{yang2024lisa} & 0.97/\textbf{2.23} & 0.91/\underline{2.09} & 0.87/\textbf{2.21} & 3.11/\textbf{2.72} & 1.47/\textbf{2.31} \\
&GTR-Loc~\cite{yu2026gtr} &  0.95/2.53 & 0.82/2.45 & 0.82/2.52 & \textbf{3.01}/2.99 & 1.40/2.62 \\
&LightLoc~\cite{li2025cvpr} & 0.98/2.76 & 0.89/2.51 & 0.86/2.67 & \underline{3.10}/3.26 & 1.46/2.80  \\ \cline{2-7} 
&HeLi-Loc-C & \underline{0.82}/2.48 & \underline{0.62}/2.23 & \underline{0.64}/2.34 & 3.23/2.88 & \underline{1.33}/2.48 \\
&HeLi-Loc & \textbf{0.75}/\underline{2.34} & \textbf{0.56}/\textbf{2.08} &       \textbf{0.56}/\underline{2.23} & 3.14/\underline{2.76} & \textbf{1.25}/\underline{2.35} \\ \hline
\multicolumn{7}{c}{\emph{QEOxford}}  \\ \hline
\multicolumn{1}{l}{} &  & \multicolumn{1}{c}{15-13-06-37} & \multicolumn{1}{c}{17-13-26-39} & \multicolumn{1}{c}{17-14-03-00} & \multicolumn{1}{c}{18-14-14-42} & \multicolumn{1}{c}{Avg.} \\ \hline 
& &\multicolumn{1}{c}{MTE/MRE} &\multicolumn{1}{c}{MTE/MRE} &\multicolumn{1}{c}{MTE/MRE} &\multicolumn{1}{c}{MTE/MRE} & \multicolumn{1}{c}{MTE/MRE} \\ \hline
\multirow{4}{*}{\rotatebox[origin=c]{90}{APR}} &NIDALoc~\cite{yu2023nidaloc} & 3.71/1.50 & 5.40/1.40 & 3.94/1.30 & 4.08/1.30 & 4.28/1.38 \\
&FlashMix~\cite{goswami2025flashmix} & \underline{2.04}/1.95 & \underline{1.95}/1.83 & \underline{2.44}/2.18 & 2.81/2.14 & \underline{2.31}/2.03  \\
&HypLiLoc~\cite{wang2023hypliloc}                     &           5.03/\underline{1.46}                      &            4.31/\underline{1.43}                     &           3.61/\underline{1.11}                      &                    \underline{2.61}/\underline{1.09}              &       3.89/\underline{1.27}      \\
&DiffLoc~\cite{li2024diffloc}                     &         \textbf{2.03/1.04}         &      \textbf{1.78/0.79}    &             \textbf{2.05/0.83}         &      \textbf{1.56/0.83}           &         \textbf{1.86/0.87}                        \\ \hline
\multirow{6}{*}{\rotatebox[origin=c]{90}{SCR}} &SGLoc~\cite{li2023sgloc}                         &                  1.79/1.67               &               1.81/1.76                  &               1.33/1.59                  &                    1.19/1.39              &       1.53/1.60                   \\
&LiSA~\cite{yang2024lisa}                         &            0.94/1.10                     &           1.17/1.21                      &         0.84/1.15                        &                  0.85/1.11                &         0.95/1.14                 \\
&GTR-Loc~\cite{yu2026gtr}                        &            \underline{0.77}/1.02          &     0.77/1.01      &         0.67/1.01                   &     0.80/1.07        &     0.75/1.03         \\
&LightLoc~\cite{li2025cvpr}                  &                0.82/1.12                 &            0.85/1.07                     &            0.81/1.11                     &                     0.82/1.16             &           0.83/1.12                         \\ \cline{2-7} 
&HeLi-Loc-C                 &    \underline{0.77}/\underline{0.96}                      &                 \underline{0.62}/\underline{0.89}         &        \underline{0.57}/\underline{0.91}                 &         \underline{0.61}/\underline{0.98}          &        \underline{0.64}/\underline{0.94}                  \\
&HeLi-Loc               &     \textbf{0.73}/\textbf{0.92}          &      \textbf{0.57}/\textbf{0.84}         &    \textbf{0.52}/\textbf{0.87}        &   \textbf{0.58}/\textbf{0.94}        &     \textbf{0.60}/\textbf{0.89}   \\ \hline
\end{tabular}
\vspace{-0.2cm}
\label{homo}
\end{table*}

\begin{figure*}[htbp]
\centering
\includegraphics[width=\textwidth]{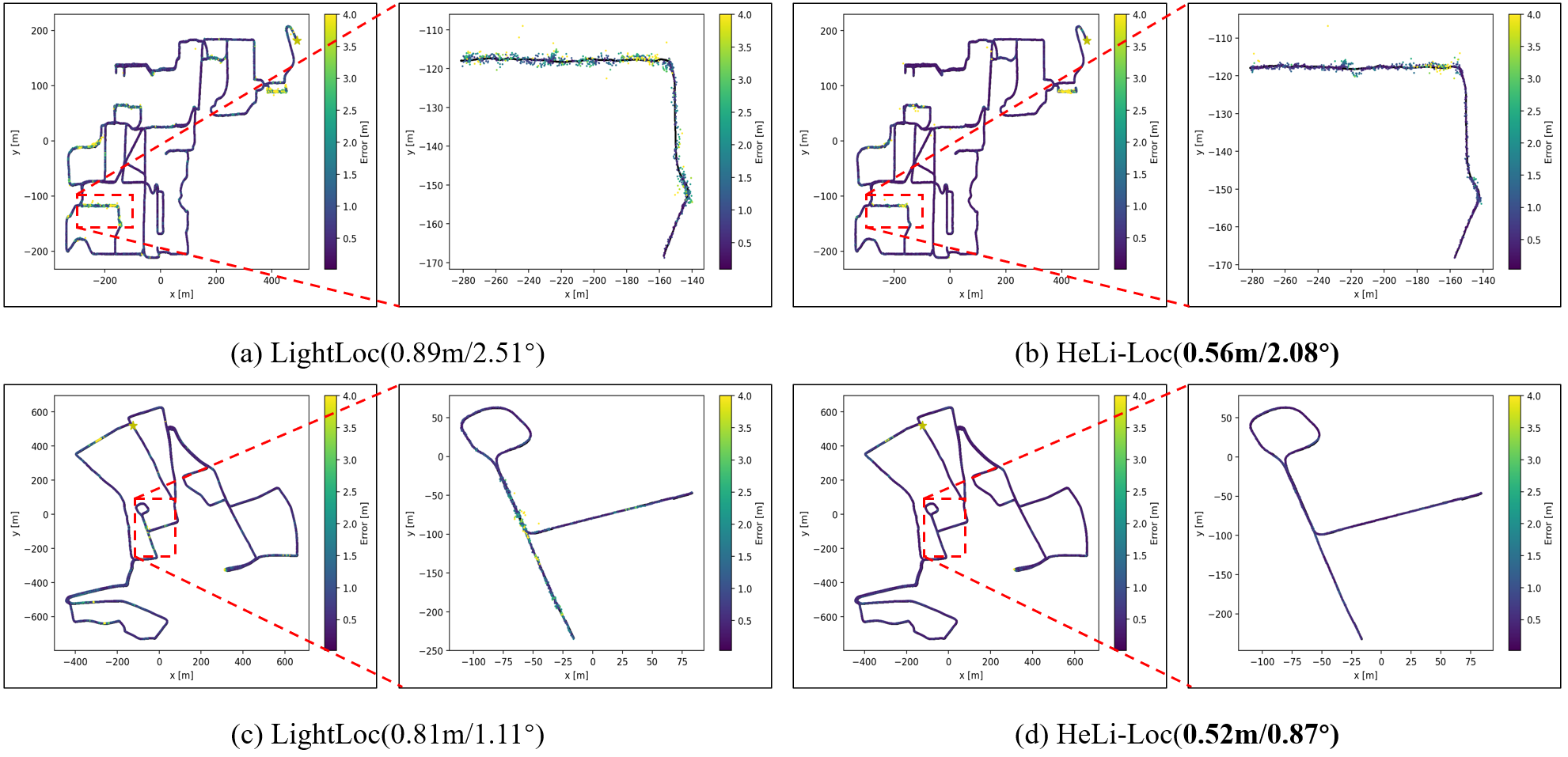}
\caption{Homogeneous localization results on 2012-02-19 in the NCLT dataset (top) and 17-14-03-00 in the QEOxford dataset (bottom). We use a heatmap with a range of 4 to represent position errors. The star denotes the start frame. The red box highlights a road section with significant improvement. The caption of each subfigure displays mean position and orientation errors.}
\vspace{-0.2cm}
\label{homo_result}
\end{figure*}

\textbf{Results.}
As shown in~\tabref{homo}, our method achieves state-of-the-art localization accuracy, with an average improvement of 14.4\% in position and 16.1\% in orientation over the second-best baseline, LightLoc. \figref{homo_result} visualizes the predicted trajectories, colored by position error, which further corroborates this finding. Additionally, our method consistently outperforms its variant HeLi-Loc-C, confirming the effectiveness of the proposed dense enhancement architecture.
It is worth noting that SCR-based methods generally underperform on the 2012-05-26 sequence, as it contains a large number of reverse-direction frames, which current SCR approaches are less capable of handling compared to state-of-the-art APR-based methods.

We next evaluate HeLi-Loc on the QEOxford dataset. Our method demonstrates even greater advantages, achieving an average improvement of 27.7\% in position and 20.5\% in orientation. Moreover, it comprehensively outperforms the more advanced GTR-Loc method, underscoring the robustness of our approach. As shown in~\figref{homo_result}, our method exhibits superior localization accuracy and robustness on challenging road segments, further validating the effectiveness of HeLi-Loc in demanding scenarios.

The superior localization robustness of our method on both the NCLT and QEOxford datasets can be attributed to two key factors. First, the refined supervisory signal for scene classification mitigates the adverse effects of signal discontinuities at road boundaries, enhancing the representational capacity of classification features and improving their auxiliary role in local feature regression. Second, the dense localization framework substantially enriches the sample points available for pose regression, thereby enabling more robust and accurate localization.

\subsection{In-depth Study of Key Designs}
\textbf{Study on global encoder.}
One of the core improvements of our method is the introduction of a pre-trained place recognition module as the global encoder for heterogeneous localization tasks. Therefore, in this section, we first assess the influence of global features derived from place recognition on both segment classification accuracy and localization precision. To this end, we perform an ablation study in which our global feature extraction module is replaced with MinkLoc3dv2~\cite{komorowski2022minkloc3dv2} and HeLiOS-S~\cite{jung2025helios}—a lightweight variant of HeLiOS.

As shown in~\tabref{Ablation_global}, improved global descriptor representational capacity leads to corresponding gains in both classification and localization accuracy. Notably, while the performance gaps among these three methods in standalone place recognition are relatively modest—particularly between MinkLoc3dv2 and HeLiOS-S—these differences become significantly amplified when the global features are integrated into our end-to-end localization pipeline. For instance, in the O-V setting, the classification accuracy gap between MinkLoc3dv2 and HeLiOS-S widens to 5 percentage points (74.2\% vs. 79.3\%), resulting in a substantial localization error difference (1.42\,m/2.37° vs. 1.32\,m/2.20°). This phenomenon highlights that our precise end-to-end architecture is highly sensitive to global feature quality: subtle improvements in global descriptor representation are propagated and amplified through the subsequent segment classification and coordinate regression stages, ultimately yielding significant gains in final localization accuracy.

\renewcommand{\arraystretch}{1.5}
\begin{table}[t]
\setlength\tabcolsep{0.1pt}
\centering
\caption{Study on global encoder selection on the Roundabout scene. We report the segment classification accuracy (\%), success rate (\%), along with the median position error (m) and orientation error (°).}
\begin{tabular}{ccccc}
\hline
    &                            & MinkLoc3dv2\cite{komorowski2022minkloc3dv2} & HeLiOS-S\cite{jung2025helios} & HeLiOS\cite{jung2025helios} \\ \hline
\multirow{3}{*}{\rotatebox[origin=c]{90}{O-V}}    & \multicolumn{1}{c}{Acc.}  &74.2         &79.3      &\textbf{81.9}       \\
 & \multicolumn{1}{c}{SR}    &78.1         &83.0      &\textbf{88.7}      \\
    & \multicolumn{1}{c}{MedTE/MedRE} &1.42/2.37    &1.32/2.20 &\textbf{1.31/1.89}        \\ \hline
\multirow{3}{*}{\rotatebox[origin=c]{90}{O-A}}    & \multicolumn{1}{c}{Acc.}  &53.2         &57.3      &\textbf{68.1}        \\
& \multicolumn{1}{c}{SR}    &66.6         &67.6      &\textbf{81.0}     \\
    & \multicolumn{1}{c}{MedTE/MedRE} &2.40/2.58    &2.45/2.66 &\textbf{1.92/1.92}        \\ \hline
\multirow{3}{*}{\rotatebox[origin=c]{90}{O-L}}    & \multicolumn{1}{c}{Acc.}  &41.1         &44.8      &\textbf{48.4}        \\
& \multicolumn{1}{c}{SR}    &48.5         &46.1      &\textbf{52.5}     \\
    & \multicolumn{1}{c}{MedTE/MedRE} &5.27/6.09    &6.38/7.06 &\textbf{4.24/4.79}        \\ \hline
\end{tabular}
\label{Ablation_global}
\end{table}

Another key enhancement to our global encoder is the adoption of a continuous supervision signal derived from clustering center distance (CC), which replaces the conventional one-hot signal based on clustering categories (OC). We proceed to assess the effect of this design choice.
As shown in~\tabref{Ablation_signal}, we compare the impact of two different supervisory signals on our proposed method in the Town scenario. The results demonstrate that, utilizing continuous signals consistently yields superior localization performance compared to the one-hot counterpart. This confirms our observation that one-hot labels tend to cause the scene classifier to oscillate or misclassify in transition regions. In contrast, continuous supervisory signals construct progressive regression targets across segment boundaries, compelling the network to learn smooth transitions from one segment to the next. 

\tabref{Ablation_signal} reveals an intriguing phenomenon: although the continuous supervision signal significantly improves localization accuracy, it yields slightly lower segment classification accuracy compared to the one-hot supervision signal. This observation motivates us to further analyze the localization success rate conditioned on both successful and failed scene classification, as shown in~\tabref{Ablation_acc}. We observe that, regardless of whether the scene classification succeeds or fails, localization assisted by classification features trained with continuous supervision consistently achieves improved success rates, particularly in the case of failed classification.

We attribute this to the nature of segment boundaries. We argue that, in transition regions between segments, classification correctness is not the dominant factor for accurate localization. Even when the classifier makes an incorrect prediction, the continuous supervision signal tends to assign the frame to a segment proximate to the ground-truth one, thereby still providing useful auxiliary information for subsequent coordinate regression. Moreover, when the classification is correct, the continuous signal conveys additional information, namely, the relative distance from the current frame to the segment center, which further facilitates precise localization.



\renewcommand{\arraystretch}{1.5}
\begin{table}[t]
\centering
\caption{Study on classification supervision signals for segment classification on the Town scene. We report the segment classification accuracy (\%), success rate (\%), along with the median position error (m) and orientation error (°).}
\begin{tabular}{cccc}
\hline
                     &                & OC            & CC           \\ \hline
\multirow{3}{*}{\rotatebox[origin=c]{90}{O-V}} &\multicolumn{1}{c}{Acc.} & 85.2 & 81.3 \\
                     & SR       & 71.4    & 79.6             \\
                     & MedTE/MedRE   & 1.72/3.28  & 1.37/2.40             \\ \hline
\multirow{3}{*}{\rotatebox[origin=c]{90}{O-A}} &\multicolumn{1}{c}{Acc.} & 81.8 & 77.3 \\
                     & SR      & 76.3     & 81.5             \\
                     & MedTE/MedRE  & 1.70/2.36  & 1.54/1.98             \\ \hline
\multirow{3}{*}{\rotatebox[origin=c]{90}{O-L}} &\multicolumn{1}{c}{Acc.} & 73.6 & 71.7 \\
                     & SR      & 69.7     & 74.3             \\
                     & MedTE/MedRE   & 2.23/3.32  & 1.87/2.70             \\ \hline
\end{tabular}
\label{Ablation_signal}
\end{table}

\renewcommand{\arraystretch}{1.5}
\begin{table}[t]
\setlength\tabcolsep{5pt}
\centering
\caption{Localization success rate (\%) under conditions of successful classification (SC) or failed classification (FC).}

\begin{tabular}{ccccccc}
\hline
   & \multicolumn{2}{c}{O-V} & \multicolumn{2}{c}{O-A} & \multicolumn{2}{c}{O-L}  \\ \cmidrule(r){2-3}\cmidrule(r){4-5}\cmidrule(r){6-7}
   &SR$|$SC &SR$|$FC &SR$|$SC &SR$|$FC &SR$|$SC &SR$|$FC \\ \hline
OC & 78.8 & 28.7 & 85.1 & 37.0 & 80.8  & 38.8             \\
CC & 87.6 & 44.5 & 88.1 & 58.8 & 86.3  & 44.3             \\ \hline
\end{tabular}
\label{Ablation_acc}
\end{table}

\textbf{Study on dense regressor training.}
We investigate several supervision strategies for dense regression: i) \emph{RP}, which uses the ground-truth relative pose between dense and sparse points; ii) \emph{RP*}, which uses the relative pose from the predicted sparse point to the ground-truth dense point; and iii) \emph{WP}, which directly employs the ground-truth world coordinates of dense points as supervision, as adopted in our method.


The results of the three strategies are presented in~\tabref{Ablation_regressor}. Among them, \emph{WP} achieves the highest success rates and the lowest median position and orientation errors. This indicates that direct supervision with ground-truth coordinates preserves global spatial consistency, which is crucial for accurate dense coordinate regression.

\renewcommand{\arraystretch}{1.5}
\begin{table}[t]
\centering
\caption{Study on supervision target selection for dense regressor training on the Roundabout scene. We report the success rate (\%), along with the median position error (m) and orientation error (°).}
\begin{tabular}{ccccc}
\hline
    &                            & RP & RP* & WP \\ \hline
\multirow{2}{*}{\rotatebox[origin=c]{90}{O-V}} & \multicolumn{1}{c}{SR}    &    88.0     &  88.1    &\textbf{88.7}      \\
    & \multicolumn{1}{c}{MedTE/MedRE} &1.40/2.01   &1.42/1.97 &\textbf{1.31/1.89}        \\ \hline
\multirow{2}{*}{\rotatebox[origin=c]{90}{O-A}} & \multicolumn{1}{c}{SR}    &    80.2     &  80.0    &\textbf{81.0}     \\
    & \multicolumn{1}{c}{MedTE/MedRE} &2.08/2.05   &2.07/2.04 &\textbf{1.92/1.92}        \\ \hline
\multirow{2}{*}{\rotatebox[origin=c]{90}{O-L}} & \multicolumn{1}{c}{SR}    &    51.1     &  51.1    &\textbf{52.5}        \\
    & \multicolumn{1}{c}{MedTE/MedRE} &4.63/5.06    &4.61/5.05 &\textbf{4.24/4.79}        \\ \hline
\end{tabular}
\label{Ablation_regressor}
\end{table}

\textbf{Study on coarse to fine pose estimation.}
\tabref{Ablation_DE} studies the impact of different sample selection strategies on localization accuracy. \emph{FD} refers to using all dense points located in the vicinity of sparse inliers. \emph{RD} refers to randomly sampling dense points from those near sparse inliers. \emph{S} indicates whether sparse points are included. Results show that randomly sampling dense points near sparse inliers, together with the inclusion of sparse points for pose estimation, achieves the best results. This indicates that simply increasing the number of dense points does not guarantee improved performance. We attribute this to the inherent near-dense and far-sparse distribution characteristics of LiDAR scans: using all dense points tends to bias the inlier selection toward regions closer to the sensor center, which shortens the effective baseline for pose estimation and consequently degrades localization accuracy. Notably, incorporating sparse points into pose estimation consistently improves performance under both sampling strategies, suggesting that sparse points serve as effective global constraints that complement the local information provided by dense points.



\renewcommand{\arraystretch}{1.5}
\begin{table}[t]
    \centering
    \caption{Study on point sampling strategy. FD: all dense points near sparse inliers. RD: randomly sampled dense points near sparse inliers. S: sparse points.
    }
    \begin{tabular}{ccccc}
        \toprule
         \multirow{2}*{\textbf{FD}} & \multirow{2}*{\textbf{RD}} & \multirow{2}*{\textbf{S}} & NCLT & QEOxford \\ \cmidrule(r){4-5}
         & & & MTE/MRE & MTE/MRE \\ \hline
         \checkmark & & & 1.33/2.76 & 0.62/1.02 \\
          &\checkmark& & 1.26/2.50 & \textbf{0.60}/0.95 \\
         \checkmark & &\checkmark & 1.28/2.45 & 0.61/0.94 \\
          &\checkmark  &\checkmark & \textbf{1.25}/\textbf{2.35} & \textbf{0.60}/\textbf{0.89} \\ \bottomrule
    \end{tabular}
    
    \label{Ablation_DE}
\end{table}

\subsection{Runtime}
We evaluate the runtime of our method on an Intel(R) Xeon(R) Platinum 8474C with 64 GB of RAM and a single NVIDIA RTX 4090 GPU. In heterogeneous LiDAR localization experiments, the average inference times for Ouster, Velodyne, Aeva, and Avia test data are 70\,ms, 34\,ms, 61\,ms, and 32\,ms, respectively. In homogeneous LiDAR localization experiments, HeLi-Loc achieves average runtimes of 67\,ms on NCLT and 27\,ms on QEOxford. These results demonstrate that our approach meets the requirements for real-time operation.


\section{CONCLUSION}
This paper introduces HeLi-Loc, the first study to address the end-to-end localization problem for heterogeneous LiDAR. We integrate a global feature backbone from heterogeneous LiDAR place recognition into our framework while preserving the end-to-end manner. This module performs preliminary segment-level classification of the input point cloud, thereby relieving the pressure of direct global regression. Together with the heterogeneously trained local feature encoder, it substantially boosts both robustness and accuracy in heterogeneous localization tasks. Observing that classification errors are often introduced near segment boundaries, we propose a continuous supervision scheme for segment classification, which significantly mitigates the adverse effects of such errors and improves localization accuracy. Furthermore, we introduce a dense enhancement architecture that employs a sparse-to-dense regression mechanism to provide rich and reliable scene point candidates for coarse-to-fine pose estimation. Comprehensive experiments on challenging large-scale outdoor datasets, including HeLiPR, NCLT, and QEOxford, demonstrate that our approach achieves significantly superior heterogeneous end-to-end localization performance, while also attaining state-of-the-art results under homogeneous localization settings.

Nevertheless, our method is constrained to ground scenarios. Future work will explore its extension to aerial-ground LiDAR global localization.    

\footnotesize{
\bibliographystyle{IEEEtran}
\bibliography{new}

@article{goswami2024salsa,
  title={{Salsa: Swift adaptive lightweight self-attention for enhanced lidar place recognition}},
  author={Goswami, Raktim Gautam and Patel, Naman and Krishnamurthy, Prashanth and Khorrami, Farshad},
  journal={IEEE Robotics and Automation Letters},
  volume={9},
  number={10},
  pages={8242--8249},
  year={2024},
  publisher={IEEE}
}

@article{Shi2024Fast,
  title={{Fast and accurate deep loop closing and relocalization for reliable LiDAR SLAM}},
  author={Shi, Chenghao and Chen, Xieyuanli and Xiao, Junhao and Dai, Bin and Lu, Huimin},
  journal={IEEE Transactions on Robotics},
  volume={40},
  pages={2620--2640},
  year={2024},
  publisher={IEEE}
}

@article{fischler1981random,
  title={{Random sample consensus: a paradigm for model fitting with applications to image analysis and automated cartography}},
  author={Fischler, Martin A and Bolles, Robert C},
  journal={Communications of the ACM},
  volume={24},
  number={6},
  pages={381--395},
  year={1981},
  publisher={ACM New York, NY, USA}
}

@inproceedings{barnes2020oxford,
  title={{The oxford radar robotcar dataset: A radar extension to the oxford robotcar dataset}},
  author={Barnes, Dan and Gadd, Matthew and Murcutt, Paul and Newman, Paul and Posner, Ingmar},
  booktitle={2020 IEEE international conference on robotics and automation (ICRA)},
  pages={6433--6438},
  year={2020},
  organization={IEEE}
}

@article{carlevaris2016university,
  title={{University of Michigan North Campus long-term vision and lidar dataset}},
  author={Carlevaris-Bianco, Nicholas and Ushani, Arash K and Eustice, Ryan M},
  journal={The International Journal of Robotics Research},
  volume={35},
  number={9},
  pages={1023--1035},
  year={2016},
  publisher={Sage Publications Sage UK: London, England}
}

@article{wang2021pointloc,
  title={{Pointloc: Deep pose regressor for lidar point cloud localization}},
  author={Wang, Wei and Wang, Bing and Zhao, Peijun and Chen, Changhao and Clark, Ronald and Yang, Bo and Markham, Andrew and Trigoni, Niki},
  journal={IEEE Sensors Journal},
  volume={22},
  number={1},
  pages={959--968},
  year={2021},
  publisher={IEEE}
}

@article{qi2017pointnet++,
  title={{Pointnet++: Deep hierarchical feature learning on point sets in a metric space}},
  author={Qi, Charles Ruizhongtai and Yi, Li and Su, Hao and Guibas, Leonidas J},
  journal={Advances in neural information processing systems},
  volume={30},
  year={2017}
}

@article{yu2022lidar,
  title={{LiDAR-based localization using universal encoding and memory-aware regression}},
  author={Yu, Shangshu and Wang, Cheng and Wen, Chenglu and Cheng, Ming and Liu, Minghao and Zhang, Zhihong and Li, Xin},
  journal={Pattern Recognition},
  volume={128},
  pages={108685},
  year={2022},
  publisher={Elsevier}
}

@article{yu2023nidaloc,
  title={{Nidaloc: Neurobiologically inspired deep lidar localization}},
  author={Yu, Shangshu and Sun, Xiaotian and Li, Wen and Wen, Chenglu and Yang, Yunuo and Si, Bailu and Hu, Guosheng and Wang, Cheng},
  journal={IEEE Transactions on Intelligent Transportation Systems},
  volume={25},
  number={5},
  pages={4278--4289},
  year={2023},
  publisher={IEEE}
}

@article{yu2022stcloc,
  title={{Stcloc: Deep lidar localization with spatio-temporal constraints}},
  author={Yu, Shangshu and Wang, Cheng and Lin, Yitai and Wen, Chenglu and Cheng, Ming and Hu, Guosheng},
  journal={IEEE Transactions on Intelligent Transportation Systems},
  volume={24},
  number={1},
  pages={489--500},
  year={2022},
  publisher={IEEE}
}

@inproceedings{wang2023hypliloc,
  title={{Hypliloc: Towards effective lidar pose regression with hyperbolic fusion}},
  author={Wang, Sijie and Kang, Qiyu and She, Rui and Wang, Wei and Zhao, Kai and Song, Yang and Tay, Wee Peng},
  booktitle={Proceedings of the IEEE/CVF Conference on Computer Vision and Pattern Recognition},
  pages={5176--5185},
  year={2023}
}

@inproceedings{li2024diffloc,
  title={{Diffloc: Diffusion model for outdoor lidar localization}},
  author={Li, Wen and Yang, Yuyang and Yu, Shangshu and Hu, Guosheng and Wen, Chenglu and Cheng, Ming and Wang, Cheng},
  booktitle={Proceedings of the IEEE/CVF Conference on Computer Vision and Pattern Recognition},
  pages={15045--15054},
  year={2024}
}

@inproceedings{goswami2025flashmix,
  title={{Flashmix: Fast map-free LiDAR localization via feature mixing and contrastive-constrained accelerated training}},
  author={Goswami, Raktim Gautam and Patel, Naman and Krishnamurthy, Prashanth and Khorrami, Farshad},
  booktitle={2025 IEEE/CVF Winter Conference on Applications of Computer Vision (WACV)},
  pages={2011--2020},
  year={2025},
  organization={IEEE}
}

@inproceedings{li2023sgloc,
  title={{SGLoc: Scene geometry encoding for outdoor LiDAR localization}},
  author={Li, Wen and Yu, Shangshu and Wang, Cheng and Hu, Guosheng and Shen, Siqi and Wen, Chenglu},
  booktitle={Proceedings of the IEEE/CVF Conference on Computer Vision and Pattern Recognition},
  pages={9286--9295},
  year={2023}
}

@inproceedings{yang2024lisa,
  title={{Lisa: Lidar localization with semantic awareness}},
  author={Yang, Bochun and Li, Zijun and Li, Wen and Cai, Zhipeng and Wen, Chenglu and Zang, Yu and Muller, Matthias and Wang, Cheng},
  booktitle={Proceedings of the IEEE/CVF Conference on Computer Vision and Pattern Recognition},
  pages={15271--15280},
  year={2024}
}

@article{luo2025bevplace++,
  title={{Bevplace++: Fast, robust, and lightweight lidar global localization for unmanned ground vehicles}},
  author={Luo, Lun and Cao, Si-Yuan and Li, Xiaorui and Xu, Jintao and Ai, Rui and Yu, Zhu and Chen, Xieyuanli},
  journal={IEEE Transactions on Robotics},
  year={2025},
  publisher={IEEE}
}

@article{loshchilov2017decoupled,
  title={{Decoupled weight decay regularization}},
  author={Loshchilov, Ilya and Hutter, Frank},
  journal={arXiv preprint arXiv:1711.05101},
  year={2017}
}

@inproceedings{li2025cvpr,
  title={{LightLoc: Learning outdoor LiDAR localization at light speed}},
  author={Li, Wen and Liu, Chen and Yu, Shangshu and Liu, Dunqiang and Zhou, Yin and Shen, Siqi and Wen, Chenglu and Wang, Cheng},
  booktitle={Proceedings of the Computer Vision and Pattern Recognition Conference},
  pages={6680--6689},
  year={2025}
}

@inproceedings{wang2025iros,
  title={{BEVDiffLoc: End-to-end LiDAR global localization in BEV view based on diffusion model}},
  author={Wang, Ziyue and Shi, Chenghao and Wang, Neng and Yu, Qinghua and Chen, Xieyuanli and Lu, Huimin},
  booktitle={2025 IEEE/RSJ International Conference on Intelligent Robots and Systems (IROS)},
  pages={16240--16246},
  year={2025},
  organization={IEEE}
}

@inproceedings{yang2025raloc,
  title={{RALoc: Enhancing Outdoor LiDAR Localization via Rotation Awareness}},
  author={Yang, Yuyang and Li, Wen and Ao, Sheng and Xu, Qingshan and Yu, Shangshu and Guo, Yu and Zhou, Yin and Shen, Siqi and Wang, Cheng},
  booktitle={Proceedings of the IEEE/CVF International Conference on Computer Vision},
  pages={3304--3313},
  year={2025}
}

@article{mu2026beyond,
  title={{Beyond Ground: Map-Free LiDAR Relocalization for UAVs}},
  author={Mu, Hengyu and Wu, Jianshi and Guo, Yuxin and Lin, XianLian and Hu, Qingyong and Ao, Sheng and Wen, Chenglu and Wang, Cheng},
  journal={arXiv e-prints},
  pages={arXiv--2602},
  year={2026}
}

@article{yu2026gtr,
  title={{GTR-Loc: Geospatial Text Regularization Assisted Outdoor LiDAR Localization}},
  author={Yu, Shangshu and Li, Wen and Sun, Xiaotian and Yuan, Zhimin and Wang, Xin and Wang, Sijie and She, Rui and Wang, Cheng},
  journal={Advances in Neural Information Processing Systems},
  volume={38},
  pages={136468--136490},
  year={2026}
}

@article{jung2024helipr,
  title={{HeLiPR: Heterogeneous LiDAR dataset for inter-LiDAR place recognition under spatiotemporal variations}},
  author={Jung, Minwoo and Yang, Wooseong and Lee, Dongjae and Gil, Hyeonjae and Kim, Giseop and Kim, Ayoung},
  journal={The International Journal of Robotics Research},
  volume={43},
  number={12},
  pages={1867--1883},
  year={2024},
  publisher={SAGE Publications Sage UK: London, England}
}

@inproceedings{jung2025helios,
  title={{HeLiOS: Heterogeneous LiDAR place recognition via overlap-based learning and local spherical transformer}},
  author={Jung, Minwoo and Jung, Sangwoo and Gil, Hyeonjae and Kim, Ayoung},
  booktitle={2025 IEEE International Conference on Robotics and Automation (ICRA)},
  pages={2204--2211},
  year={2025},
  organization={IEEE}
}

@article{gao2025multi,
  title={{Multi-Sector Overlap Loss: A Universal Framework for One-Shot 6DoF Global Localization Across Heterogeneous LiDARs}},
  author={Gao, Wang and Huang, Feixuan and Liu, Hong and Pan, Shuguo and Zhao, Heng},
  journal={IEEE Robotics and Automation Letters},
  year={2025},
  publisher={IEEE}
}

@article{yuan2024btc,
  title={{Btc: A binary and triangle combined descriptor for 3-d place recognition}},
  author={Yuan, Chongjian and Lin, Jiarong and Liu, Zheng and Wei, Hairuo and Hong, Xiaoping and Zhang, Fu},
  journal={IEEE Transactions on Robotics},
  volume={40},
  pages={1580--1599},
  year={2024},
  publisher={IEEE}
}

@article{kim2024narrowing,
  title={{Narrowing your fov with solid: Spatially organized and lightweight global descriptor for fov-constrained lidar place recognition}},
  author={Kim, Hogyun and Choi, Jiwon and Sim, Taehu and Kim, Giseop and Cho, Younggun},
  journal={IEEE Robotics and Automation Letters},
  volume={9},
  number={11},
  pages={9645--9652},
  year={2024},
  publisher={IEEE}
}

@inproceedings{brachmann2023accelerated,
  title={{Accelerated coordinate encoding: Learning to relocalize in minutes using rgb and poses}},
  author={Brachmann, Eric and Cavallari, Tommaso and Prisacariu, Victor Adrian},
  booktitle={Proceedings of the IEEE/CVF Conference on Computer Vision and Pattern Recognition},
  pages={5044--5053},
  year={2023}
}

@inproceedings{wang2024glace,
  title={{Glace: Global local accelerated coordinate encoding}},
  author={Wang, Fangjinhua and Jiang, Xudong and Galliani, Silvano and Vogel, Christoph and Pollefeys, Marc},
  booktitle={Proceedings of the IEEE/CVF Conference on Computer Vision and Pattern Recognition},
  pages={21562--21571},
  year={2024}
}

@inproceedings{izquierdo2024optimal,
  title={{Optimal transport aggregation for visual place recognition}},
  author={Izquierdo, Sergio and Civera, Javier},
  booktitle={Proceedings of the ieee/cvf conference on computer vision and pattern recognition},
  pages={17658--17668},
  year={2024}
}

@inproceedings{smith2019super,
  title={{Super-convergence: Very fast training of neural networks using large learning rates}},
  author={Smith, Leslie N and Topin, Nicholay},
  booktitle={Artificial intelligence and machine learning for multi-domain operations applications},
  volume={11006},
  pages={369--386},
  year={2019},
  organization={SPIE}
}

@inproceedings{komorowski2022minkloc3dv2,
  title={{Improving point cloud based place recognition with ranking-based loss and large batch training}},
  author={Komorowski, Jacek},
  booktitle={2022 26th international conference on pattern recognition (ICPR)},
  pages={3699--3705},
  year={2022},
  organization={IEEE}
}

@inproceedings{choy20194d,
  title={{4d spatio-temporal convnets: Minkowski convolutional neural networks}},
  author={Choy, Christopher and Gwak, JunYoung and Savarese, Silvio},
  booktitle={Proceedings of the IEEE/CVF conference on computer vision and pattern recognition},
  pages={3075--3084},
  year={2019}
}

@article{yuan2023category,
  title={{Category-level adversaries for outdoor LiDAR point clouds cross-domain semantic segmentation}},
  author={Yuan, Zhimin and Wen, Chenglu and Cheng, Ming and Su, Yanfei and Liu, Weiquan and Yu, Shangshu and Wang, Cheng},
  journal={IEEE Transactions on Intelligent Transportation Systems},
  volume={24},
  number={2},
  pages={1982--1993},
  year={2023},
  publisher={IEEE}
}

@article{han2024epurate,
  title={{Epurate-net: Efficient progressive uncertainty refinement analysis for traffic environment urban road detection}},
  author={Han, Ting and Chen, Siyu and Li, Chuanmu and Wang, Zongyue and Su, Jinhe and Huang, Min and Cai, Guorong},
  journal={IEEE Transactions on Intelligent Transportation Systems},
  volume={25},
  number={7},
  pages={6617--6632},
  year={2024},
  publisher={IEEE}
}

@article{zhao2025indoor,
  title={{Indoor robot mapping and navigation system based on cyber-physical systems: integration of SLAM algorithm and visual information}},
  author={Zhao, Jianwei and Wu, Yubo and Bao, Wei and Shi, Jingxiang and Liu, Xingguo},
  journal={IEEE Transactions on Intelligent Transportation Systems},
  volume={26},
  number={9},
  pages={14421--14431},
  year={2025},
  publisher={IEEE}
}

@article{chen2024end,
  title={{End-to-end autonomous driving: Challenges and frontiers}},
  author={Chen, Li and Wu, Penghao and Chitta, Kashyap and Jaeger, Bernhard and Geiger, Andreas and Li, Hongyang},
  journal={IEEE Transactions on Pattern Analysis and Machine Intelligence},
  volume={46},
  number={12},
  pages={10164--10183},
  year={2024},
  publisher={IEEE}
}

@article{fan2024integrating,
  title={{Integrating artificial intelligence with SLAM technology for robotic navigation and localization in unknown environments}},
  author={Fan, Chao and Li, Zihan and Ding, Weike and Zhou, Huiming and Qian, Kun},
  journal={International Journal of Robotics and Automation},
  volume={29},
  number={4},
  pages={215--230},
  year={2024}
}
}

\begin{IEEEbiography}[{\includegraphics[width=1in,height=1.25in,clip,keepaspectratio]{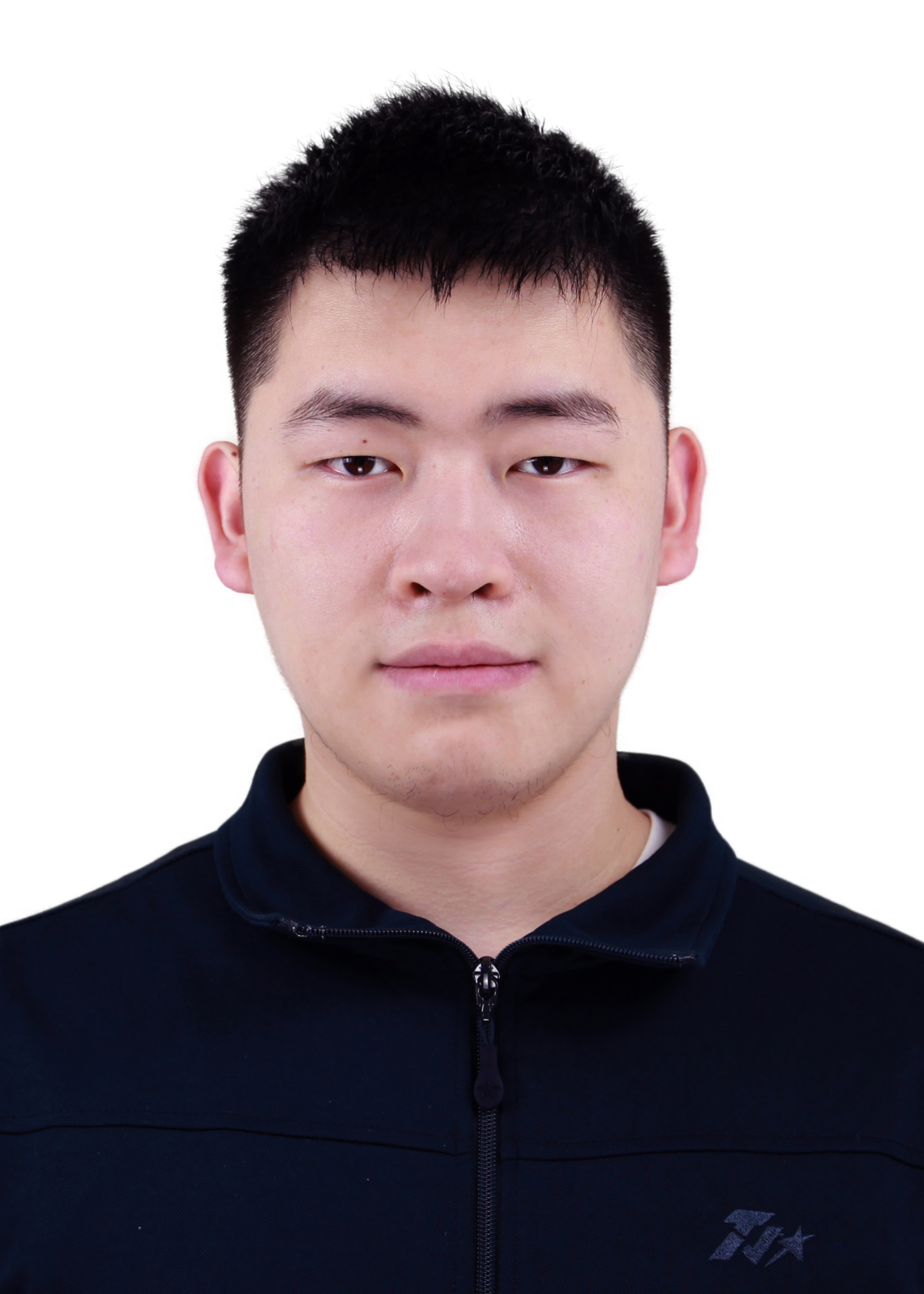}}]{Ziyue Wang} received the B.E. degree from Nanjing University of Science and Technology, Nanjing, China, in 2023. He is currently pursuing the Ph.D degree with the National University of Defense Technology, Changsha, China. His research focuses on end-to-end localization based on LiDAR.
\end{IEEEbiography}

\begin{IEEEbiography}[{\includegraphics[width=1in,height=1.25in,clip,keepaspectratio]{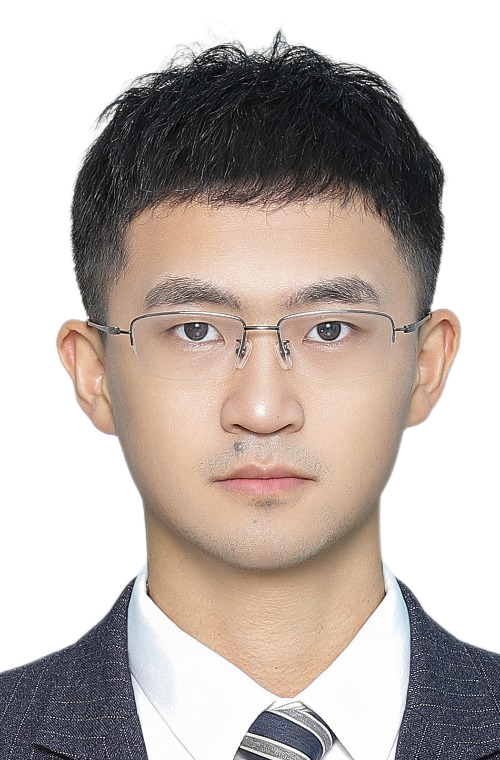}}]{Chenghao Shi} received the B.E. degree from Nanjing University of Aeronautics and Astronautics (NUAA) and the M.E. and Ph.D. degrees in robotics from the National University of Defense Technology (NUDT), China, in 2017, 2019, and 2024, respectively. He is currently a Lecturer with the NUDT, China. His research interests include localization and mobile robots.
\end{IEEEbiography}

\begin{IEEEbiography}[{\includegraphics[width=1in,height=1.25in,clip,keepaspectratio]{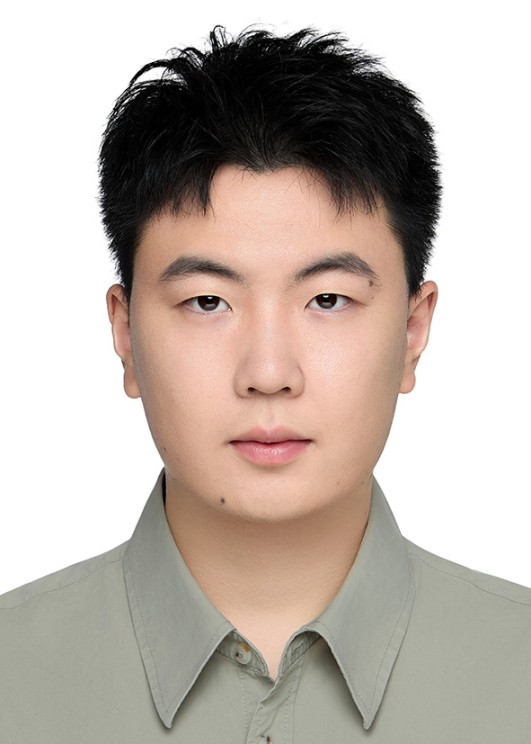}}]{Junpeng Xu} received the B.E. degree in robotics engineering from the School of Electrical Engineering and Information, Southwest Petroleum University, Chengdu, China, in 2023. He is currently a Ph.D. student at the National University of Defense Technology (NUDT). His research interests include the teleoperation of humanoid robots, Human-machine shared control, and humanoid robot loco-manipulation.
\end{IEEEbiography}

\begin{IEEEbiography}[{\includegraphics[width=1in,height=1.25in,clip,keepaspectratio]{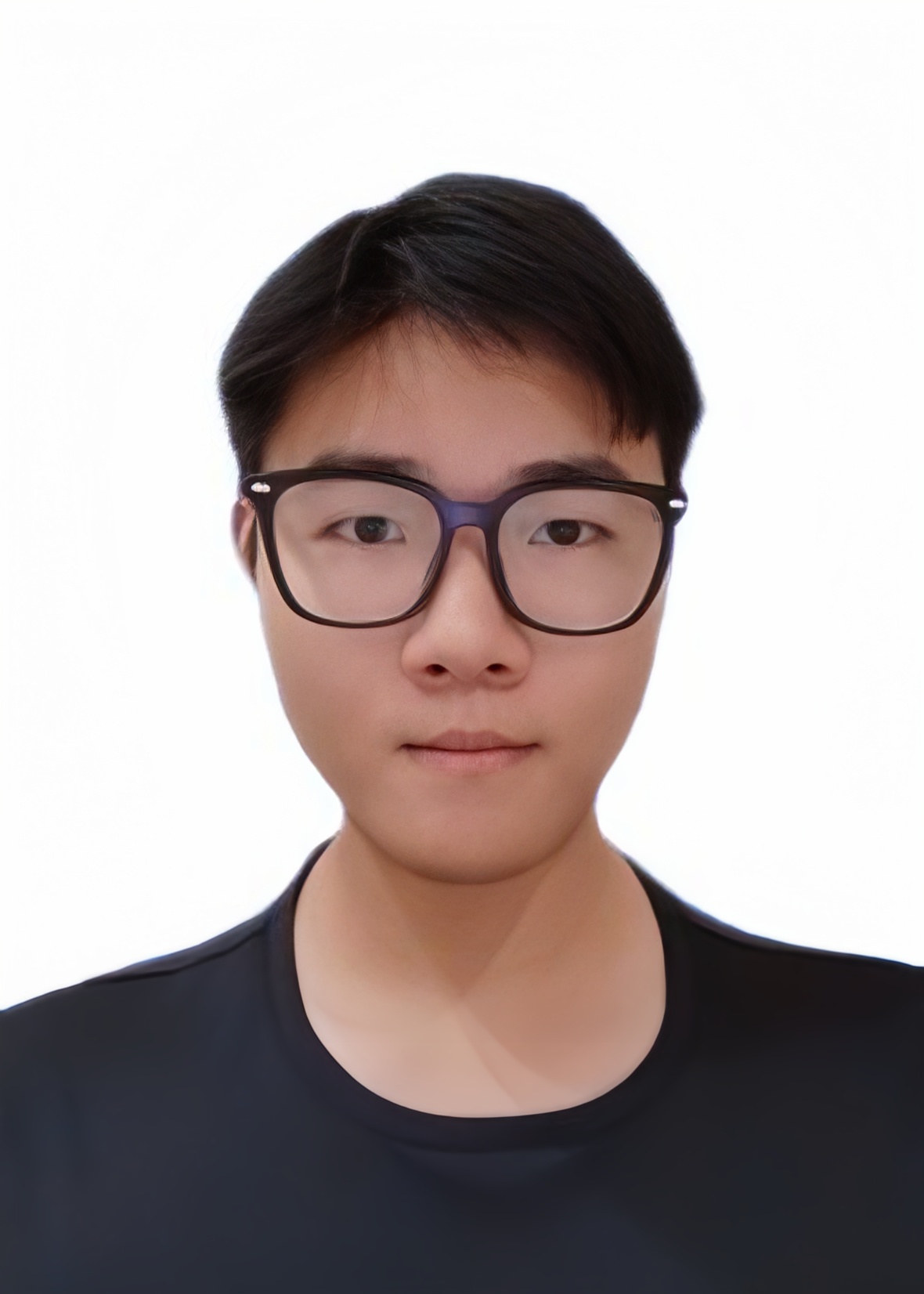}}]{Ke Gui} received the B.E. degree from Nanjing University of Science and Technology, Nanjing, China, in 2023. He is currently pursuing the master’s degree with the National University of Defense Technology, Changsha, China. His research interests include Dynamic SLAM and Uncertainty Modeling.
\end{IEEEbiography}

\begin{IEEEbiography}[{\includegraphics[width=1in,height=1.25in,clip,keepaspectratio]{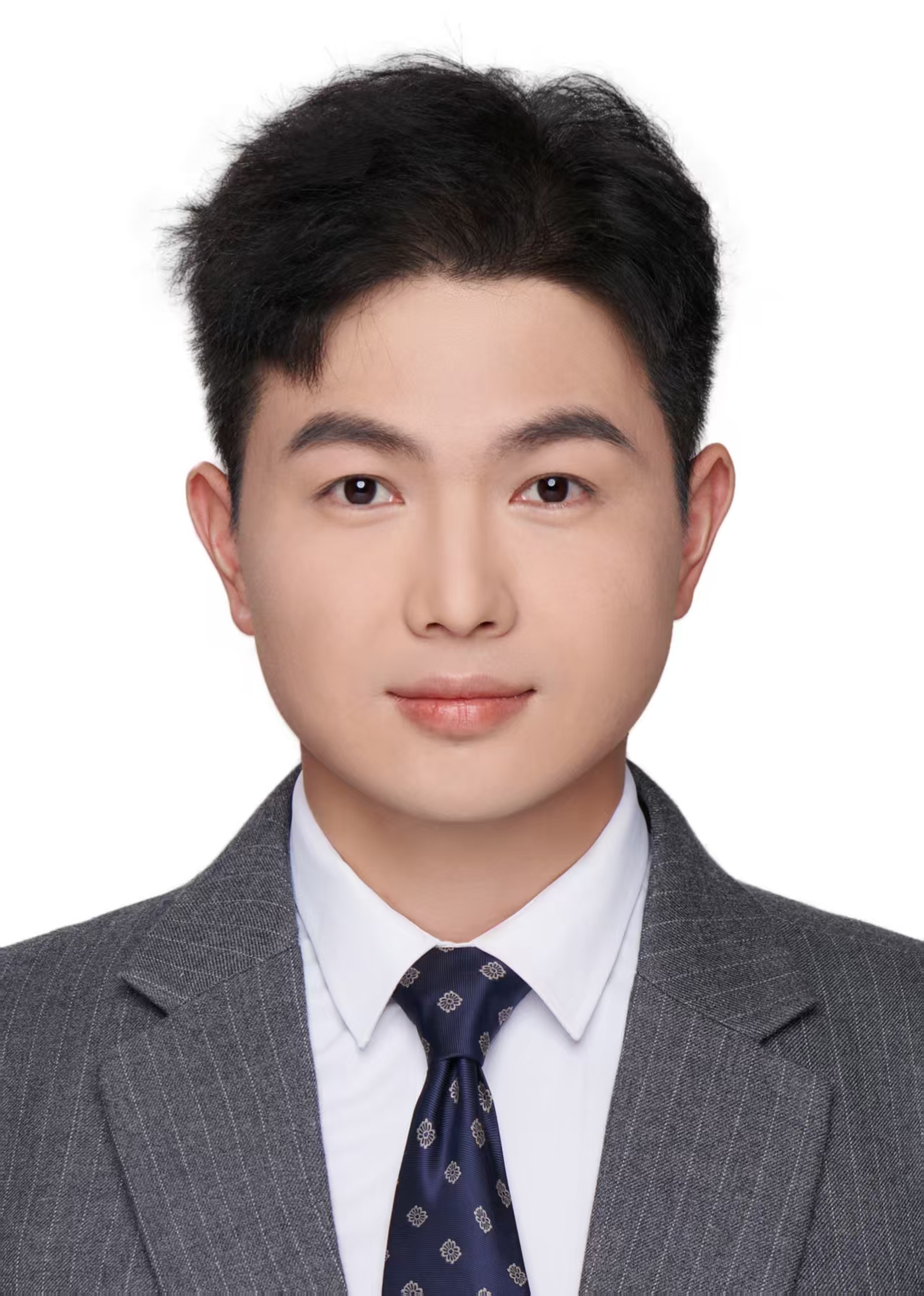}}]{Shuaifeng Jiao} received the M.S. degree inelectronic information from the University ofElectronic Science and Technology of China,Chengdu, China, in 2023. He is currently pursu-ing the Ph.D. degree in control science and en.gineering at the National University of DefenseTechnology, Changsha, China.His research interests include robot perception and localization.
\end{IEEEbiography}

\begin{IEEEbiography}[{\includegraphics[width=1in,height=1.25in,clip,keepaspectratio]{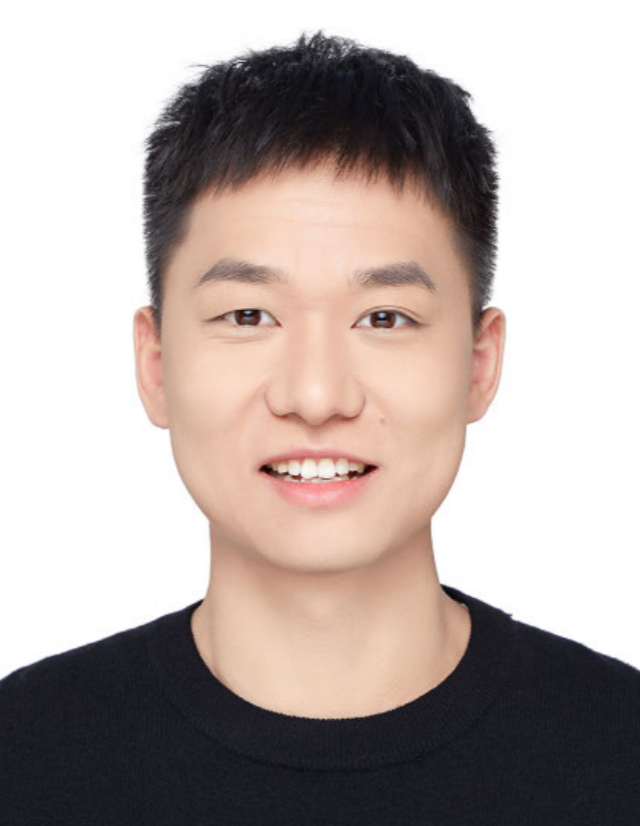}}]{Xieyuanli Chen} received the bachelor’s degree in electrical engineering and automation from Hunan University, China, in 2015, the master’s degree in robotics from the National University of Defense Technology (NUDT), China, in 2017, and the Ph.D. degree from the Photogrammetry and Robotics Laboratory, University of Bonn. He joined the College of Intelligence Science and Technology, NUDT, in 2023, where he is currently an Associate Professor. He is a member of the Technical Committee of RoboCup Rescue Robot League (RRL).
\end{IEEEbiography}

\begin{IEEEbiography}[{\includegraphics[width=1in,height=1.25in,clip,keepaspectratio]{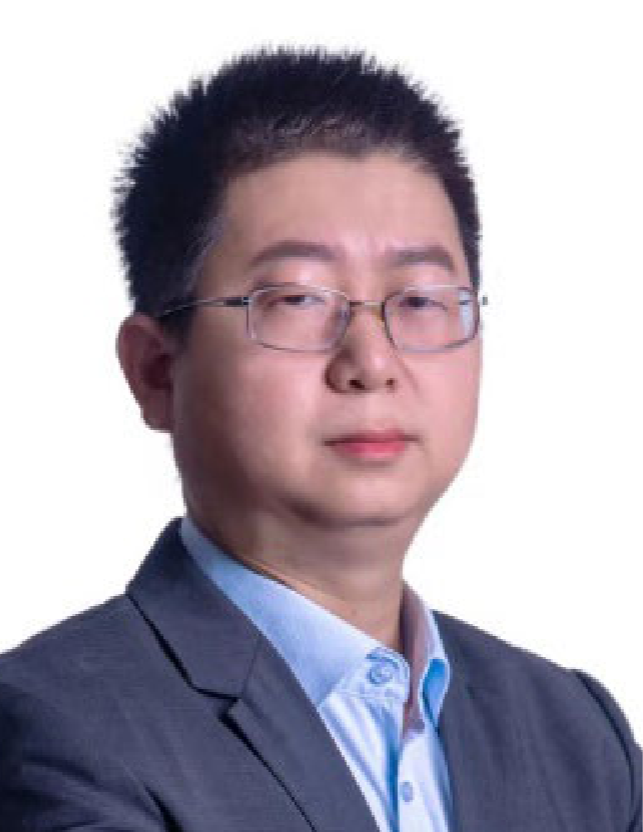}}]{Huimin Lu} received the B.E. degree in automation and the M.E. and Ph.D. degrees in control science and engineering from the National University of Defense Technology (NUDT), Changsha, China, in 2003, 2005, and 2010, respectively. He joined the College of Intelligence Science and Technology, NUDT, in 2010, where he is currently a Professor. His research interests include mobile robotics, mainly robot vision, multi-robot coordination, and human–robot interaction.
\end{IEEEbiography}

\end{document}